\pdfoutput=1
\documentclass[preprint]{l4dc2027}

\usepackage{xcolor}
\usepackage{hyperref}
\hypersetup{
    pdftitle={Distributional Safety for Autonomous Driving via Neural Control Barrier Functions},
    pdfauthor={Gilbert Bahati, Paul Vernaza, John Lathrop, Eric M. Wolff},
}
\usepackage{makecell}
\usepackage{booktabs}
\usepackage{colortbl}
\usepackage{dsfont}
\definecolor{improve}{HTML}{DFF2E1}
\definecolor{regress}{HTML}{F8E0E0}
\definecolor{improvestrong}{HTML}{A9DDB0}
\definecolor{regressstrong}{HTML}{EFAFAF}
\newcommand{\good}{\cellcolor{improve}}
\newcommand{\bad}{\cellcolor{regress}}
\newcommand{\goodx}{\cellcolor{improvestrong}}
\newcommand{\badx}{\cellcolor{regressstrong}}
\usepackage{siunitx}
\DeclareMathOperator*{\argmin}{arg\,min}
\DeclareMathOperator*{\argmax}{arg\,max}

\title[CBFs for AVs]{Distributional Safety for Autonomous Driving via Neural Control Barrier Functions}
\usepackage{times}

\coltauthor{%
 \Name{Gilbert Bahati}\footnote{The author's contributions were performed while employed by GM.} \Email{gbahati@caltech.edu}\\
 \Name{Paul Vernaza} \Email{paul.vernaza@gm.com}\\
 \Name{John Lathrop} \Email{john.lathrop@gm.com}\\
 \Name{Eric M. Wolff} \Email{eric.wolff@gm.com}\\
 \addr{General Motors}
 }

\begin{document}

\maketitle

\begin{abstract}%
We present a practical way to impose safety constraints on an imitation-learned (IL) policy for autonomous driving, in such a way as to preserve the naturalistic behavior of the IL policy while greatly enhancing its safety profile. Our method applies a safety filter derived from a learned control barrier function (CBF), which only intervenes when it is necessary to avoid adverse outcomes, thus minimally interfering with the filtered IL policy. We adapt existing Neural CBF techniques to deal with the uncertainty inherent in the AV domain by training the CBF with distributional quantile regression, resulting in a filter that can be tuned to achieve a desired balance of interventions versus risk aversion. When applied to the Waymo Open Sim Agents challenge, we show that this method advances the state-of-the-art in terms of improving safety while preserving realism of behavior.
\end{abstract}


\section{Introduction}

%! TEX root = main.tex

Planning safe behaviors is one of the central concerns in autonomous driving. Although recent reinforcement learning (RL) methods (\cite{cusumanotowner2025robust}) show great promise in their ability to produce safe behaviors, they are less apt at producing human-like driving behavior than methods based on imitation learning (IL). As IL methods have the opposite characteristics, recent work has explored combining RL and IL in various ways (\cite{chang2026spacer,cornelisse2026humanlikeautonomy}).

In this work, we propose an alternate solution of combining an IL policy with a learned {\em safety filter} that rejects unsafe actions, in the hope of obtaining the best of both worlds: behavior that is both socially acceptable and safe. We implement the safety filter via a Control Barrier Function (CBF). Our main contribution is providing a recipe for learning a CBF-based safety filter that significantly improves safety in practice with minimal interventions---thus preserving the nuanced, socially compliant behavior of the IL policy. We show empirically that this approach compares favorably to a state-of-the-art method based on combining RL with IL.

Our method builds on~\cite{so2024train}, which provides a way to learn CBFs from policy rollouts. This obviates the need to express the dynamics of a traffic scene in closed form. The cost is not being able to provide exact safety guarantees (which classical CBFs do provide): we focus instead on obtaining a good trade-off between tail risk mitigation and fidelity to the original policy. 

\begin{figure}[t]
\centering
\includegraphics[width=\textwidth]{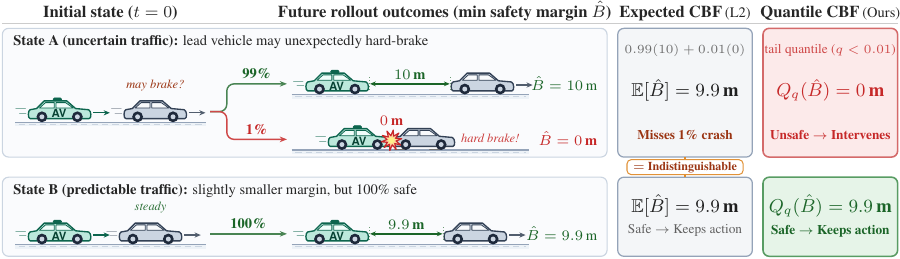}
\caption{The expected CBF is a poor proxy for risk in the presence of uncertainty: it cannot distinguish between a state that is safe 99\% of the time but collides 1\% of the time (State A, top) and a state that is safe 100\% of the time with a slightly smaller safety margin (State B, bottom). By defining the CBF in terms of quantiles of future safety margins, we can reliably detect states that are unsafe in rare cases.}
\label{fig:cbf_quantile_cartoon}
\end{figure}

Unfortunately, since \cite{so2024train} assumes deterministic dynamics, naively applying this method with stochastic dynamics yields a filter that is overly permissive. This is because the CBF approximates the {\em expected} minimum future safety margin, which can be insensitive to safety concerns that arise only rarely. Our solution is to train the CBF to be pessimistic over uncertain outcomes: this enables it to detect rare safety concerns that nonetheless need to be mitigated. This concept is illustrated in Figure~\ref{fig:cbf_quantile_cartoon}.

The following describes our approach in more detail, including the following key contributions: (1) We identify pessimism in the face of uncertainty as a key requirement to enable practical CBF-based safety filters for autonomous driving. (2) We extend \cite{so2024train} to implement pessimism in the face of uncertainty with a quantile loss, doing so in a way that is compatible with that method's value bootstrapping technique, by estimating a distribution of safety margin values. (3) We evaluate the filter in synthetic traffic and on the Waymo Open Sim Agents benchmark, demonstrating substantial collision reductions, characterizing intervention and behavioral tradeoffs, and showing ``zero-shot" transfer without CBF retraining across fine-tuned policy variants.

\subsection{Problem statement}

Our objective is to construct a safety filter that transforms a given base driving policy $\pi$ into a safe policy that is as similar as possible to $\pi$ in some sense. Let $x_t \in \mathbb R^D$ represent the state of the world at time $t$, including the AV---which we have control over---and other actors in the world, which we assume we cannot control. At each timestep, the AV observes an incomplete, potentially noisy observation $o_t$ governed by a distribution $p(o_t \mid x_t)$. It then acts by sampling an action $u_t$ (assumed discrete for simplicity) from a distribution $\mu(u_t \mid o_t)$. $\pi$ is assumed to be such a distribution.

$\pi$ is assumed to have been trained using IL given a large dataset of $(o_t, u_t)$ pairs obtained from human driving data. We assume access to a simulator in the form of a sampler for the distribution $p(x_{t+1} \mid x_t, u_t)$. This allows us to sample rollouts and mine them for safety-critical events that are predicted to occur while following $\pi$.

Our task is to use these rollouts to train a CBF-based safety filter, which takes the form of a predicate that rejects unsafe actions given the current state. We wish to do so in a way that balances paranoia over potential safety concerns with fidelity to the original policy. 

\section{Related Works}
\label{sec:related_work}
%! TEX root = main.tex

\noindent\paragraph{Learned Control Barrier Functions.}
Learning-based approaches reduce the need to construct control barrier functions (CBFs) analytically. \cite{robey2020learning} learn CBFs from safe expert demonstrations and establish sufficient conditions for their validity using data coverage and Lipschitz regularity. \cite{lindemann2024robust} extend this approach to partial observations and bounded dynamics and estimation errors, with evaluation on vision-based lane keeping. For multi-agent systems, \cite{qin2021decentralized} jointly learn decentralized controllers and neural barrier certificates using representations invariant to the number and ordering of neighboring agents. GCBF+~\cite{zhang2025gcbfplus} further develops graph-based certificates and distributed policies for large robot populations. These approaches establish that learned barriers can support scalable safety filtering, although the associated guarantees require conditions beyond low empirical training loss.

\noindent\paragraph{CBFs in Robotics and Autonomous Driving.}
CBF-based optimization has an established history in robotic and automotive control. \cite{ames2017cbfqp} combine barrier constraints with performance objectives in quadratic programs and demonstrate adaptive cruise control and lane keeping. Other robotics applications include decentralized multi-robot collision avoidance (\cite{wang2017certificates}), bipedal navigation (\cite{agrawal2017discrete}), humanoid self-collision avoidance (\cite{khazoom2022humanoid}), and legged robot navigation with perception-derived safety functions (\cite{bena2025geometry}). Our work shares a similar setting of safety filtering for autonomous driving, focusing on the uncertainty inherent in autonomous driving and improving the safety of an imitation-learned policy.

\noindent\paragraph{CBFs for Uncertain and Stochastic Systems.}
Prior work has developed robustness guarantees for CBFs applied to uncertain systems (\cite{choi2021robust}). Stochastic barrier methods bound the probability of leaving a safe set over a finite horizon: \cite{santoyo2021stochastic} develop continuous- and discrete-time formulations, while \cite{black2023riskaware} derive risk-aware CBF conditions using stochastic level-crossing analysis, and \cite{cosner2023robust} provide probabilistic guarantees in discrete time with unbounded stochastic disturbances. Distributionally robust formulations address uncertainty in the probability law itself; \cite{long2023distributionally} impose chance constraints over Wasserstein ambiguity sets constructed from model-uncertainty samples. 

Quantile-based safety estimation also has direct precedents. \cite{compton2025predictive} learn a predictor that robustifies a given CBF for a reduced-order model in order to ensure safety under a full-order model. The predictor is learned using a quantile loss; however, their method requires a CBF for a reduced-order model as input, whereas we learn a CBF from scratch with no prior CBF. {\em Distributional reachability policy optimization}~\cite{yu2024reachability} is a constrained RL method that attempts to bound the probability of taking an unsafe action by estimating quantiles of the future safety margin; however, they employ a Gaussian model of epistemic uncertainty in an RL framework, whereas we learn a nonparametric model of aleatoric uncertainty for a safety filtering application. Our work is also highly related to distributional RL (\cite{dabney2018qrdqn,dabney2018iqn}), which estimates quantiles of the reward distribution---our work applies a similar technique to estimate quantiles of the future safety margin in a CBF framework.

\noindent\paragraph{Joint Reinforcement and Imitation Learning for Safety and Realism.}
Several driving methods explicitly combine reinforcement learning (RL) and imitation learning (IL) to improve safety without discarding human-like behavior. \cite{lu2023imitation} combines a behavior-cloning term with soft actor--critic and collision/off-road rewards. Reinforcing Traffic Rules (RTR)~\cite{zhang2023rtr}  matches expert behavior subject to traffic-compliance constraints. SPACeR~\cite{chang2026spacer} and \cite{cornelisse2026humanlikeautonomy} augment RL with an IL regularizer---this approach is described in more detail in the experiments. 

\section{Background} \label{sec:background}

We provide a brief introduction to control barrier function-based safety as it relates to discrete-time systems. Consider the discrete-time control system
\begin{equation}\label{eq:discrete-time-control-system}
    x_{k+1} = F(x_k, u_k)
\end{equation}
where $x_k, x_{k+1} \in \mathcal{X} \subseteq \mathbb{R}^n$ are state vectors, $u_k \in \mathcal{U} \subseteq \mathbb{R}^m$ is an input vector, and $k \in \mathbb{N}$ is a time index.
We define safety as set exclusion from $\mathcal{A} \subseteq \mathbb{R}^n$, an \textit{avoid set}. 
We assume the avoid set can be described as the zero-sublevel set of some continuous \textit{constraint function} $h$: $\mathcal{A} := \{x \in \mathcal{X} \mid h(x) < 0\}$.
We analogously define $\mathcal{C} = X / \mathcal{A}$ as the \textit{safe set}.
Our goal is to control Equation~\eqref{eq:discrete-time-control-system} to ensure $x_k \notin \mathcal{A}$ for all $k$.

CBF-based analysis offers a safety certificate via forward invariance:
\begin{definition}\label{def:dtcbf}
    Let $B:\mathbb{R}^n \rightarrow \mathbb{R}$ be a continuous function such that $B(x) < 0$ for all $x \in \mathcal{A}$. 
    $B$ is a discrete-time control barrier function if, for some $\rho \in [0, 1)$, for all states $x$ such that $B(x) \geq 0$, there exists an input $u \in \mathcal{U}$ such that
    \begin{equation}\label{eq:dtcbf-condition}
        B(F(x, u)) \geq \rho B(x).
    \end{equation}
\end{definition}
Equation~\eqref{eq:dtcbf-condition} regulates how quickly the barrier function $B$ can decrease over a single timestep.
If a state $x_k$ belongs to $\{x\in\mathcal{X} \mid B(x) \geq 0\}$, then a suitable sequence of inputs $\{u_\ell\}_{\ell=k}^\infty$ exist that will ensure the future state evolution stays in that set for all time.
Notably, the definition of $B$ with respect to $\mathcal{A}$ ensures that $\{x\in\mathcal{X} \mid B(x) \geq 0\} \subseteq \mathcal{C}$, so that forward invariance in $\{x\in\mathcal{X} \mid B(x) \geq 0\}$ also guarantees set membership in $\mathcal{C}$.

Definition~\ref{def:dtcbf}, and its guarantees on forward invariance as described in~\cite{agrawal2017discrete}, are an existence result: if a candidate function $B$ can be shown to satisfy Equation~\eqref{eq:dtcbf-condition}, then safety is guaranteed for trajectories beginning in $\{x\in\mathcal{X} \mid B(x) \geq 0\}$.
There exist methods for \textit{constructively} building $B$ from a model of system dynamics and a constraint function $h$, using Hamilton Jacobi reachability analysis~\cite{bansal2017hjoverview,fisac2019bridging}.

\subsection{Neural CBFs}

Our method builds on~\cite{so2024train}, which provides a convenient way to construct an approximate CBF from policy rollouts. This is beneficial for multiple reasons: whereas a traditional CBF construction method would involve solving a PDE, either analytically or brute-force discretization of the domain, \cite{so2024train} allows us to treat CBF construction as a simple supervised prediction problem given rollout data. This sidesteps having to provide an explicit model as well as computational issues arising from the curse of dimensionality.

The method of~\cite{so2024train} is summarized in Algorithm~\ref{alg:ncbf}. Note that we have made certain adaptations and corrections to the equations in the original paper, detailed in Appendix~\ref{sec:supp_recursive_targets}. The algorithm alternates rolling out the policy (with the current CBF applied as a filter) and updating the CBF predictor based on targets computed from the rollouts. Essentially, the CBF is trained to predict the minimum future safety margin over future timesteps, following the policy, with some additional regularization to prevent trivial solutions. Specifically, given a rollout $x_0, \dots, x_T$ with timestep $\Delta$, the discounted CBF target $\hat{B}(x_0)$ is defined as
\begin{align}
    \hat{B}(x_0) &:= \min\left\{
        \min_{0 \le k \le T} \left[ \tilde{h}_k + e^{-\lambda k \Delta} h(x_k) \right],\;
        \tilde{h}_T + e^{-\lambda T \Delta} B_\theta(x_T)
    \right\}, \label{eq:cbf_target}\\
    \tilde{h}_k &:= \sum_{j=0}^{k-1} \left( e^{-\lambda j \Delta} - e^{-\lambda (j+1) \Delta} \right) h(x_j). \label{eq:h_tilde}
\end{align}
We note that targets for all states along a rollout can be computed in $O(T)$ via DP (see Appendix~\ref{sec:supp_recursive_targets}).

\begin{algorithm2e}[t]
    \caption{Neural CBF learning~\citep{so2024train}, adapted for discrete-time dynamics}
    \label{alg:ncbf}
    \DontPrintSemicolon
    \SetKwComment{Comment}{\# }{}
    \SetKwFunction{FRollout}{FilteredRollout}
    \SetKwFunction{FTargets}{CBFTarget}
    \SetKwProg{Fn}{function}{}{}
    \KwIn{nominal policy $\pi$, dynamics $F$, constraint function $h$, CBF network $B_\theta$, decay rate $\rho \in [0, 1)$, initial discount rate $\lambda > 0$, horizon $T$, rollouts per iteration $N$, step size $\eta$}
    \BlankLine
    \noindent\hbox to \hsize{%
    \begin{minipage}[t]{0.555\hsize}
    \While{not converged}{
        \For{$i = 1, \dots, N$}{
            Sample an initial state $x_{i,0}$\;
            $x_{i,0:T} \leftarrow \FRollout(x_{i,0}, \pi, B_\theta)$\;
            \Comment{See Eq.~\eqref{eq:cbf_target}}
            $\hat{B}_i \leftarrow \FTargets(x_{i,0:T}, B_\theta, \lambda)$\;
        }
        \Comment{No gradient through targets}
        $\theta \leftarrow \theta - \eta \nabla_\theta \frac{1}{N} \sum_{i=1}^{N} \big( B_\theta(x_{i,0}) - \hat{B}_i \big)^2$\;
        Decrease $\lambda$ toward $0$\;
    }
    \end{minipage}%
    \hfill
    \begin{minipage}[t]{0.445\hsize}
    \Fn{\FRollout{$x_0, \pi, B$}}{
        \For{$t = 0, \dots, T - 1$}{
            $\bar{u}_t \sim \pi(x_t)$\;
            $u_t \leftarrow \argmin_{u \in \mathcal{U}} \big\{ \lVert u - \bar{u}_t \rVert^2 :$\;
            \hspace{2em}$B(F(x_t, u)) \geq \rho B(x_t) \big\}$\;
            \If{infeasible}{
                $u_t \leftarrow \argmax_{u} B(F(x_t, u))$\;
            }
            $x_{t+1} \leftarrow F(x_t, u_t)$\;
        }
        \KwRet{$x_{0:T}$}\;
    }
    \end{minipage}}
\end{algorithm2e}

\section{Proposed method} \label{sec:proposed_method}

The key limitation of~\cite{so2024train} is that it applies only to deterministic systems. We generalize it to stochastic systems by using quantile regression to fit the CBF. To understand why, we first consider the loss used to train the CBF in~\cite{so2024train}, which can be written as:
\begin{equation}
\mathbb E_{x_0} (B_\theta(x_0) - \hat B(x_0))^2, \label{eq:cbf_l2}
\end{equation}
where $\hat B(x_0)$ represents the empirical minimum future safety margin under some policy $\pi$. Now consider applying this loss in the stochastic case: $\hat B(x_0)$ becomes a random variable. A classic result about L2 regression (\cite{hastie2009elements}) implies that, in the non-parametric limit, the optimal predictor is just the conditional expectation: $B_\theta^*(x_0) = \mathbb E[ \hat B \mid x_0 ].$

Figure~\ref{fig:cbf_quantile_cartoon} illustrates why this is a problem. We therefore redefine the regression target to be the $q$ quantile of the random variable $(\hat B \mid x_0)$, where $q \in [0,1]$ is a parameter: lower $q$ makes the resulting safety filter more risk-averse. Given samples of $(\hat B \mid x_0)$, we can solve the quantile regression problem by applying the {\em pinball loss} (\cite{koenker1978regression}). The resulting loss can be written as
\begin{equation}
\mathbb E_{x_0} \, \rho_q\big(\hat B(x_0) - B_\theta(x_0)\big),
\qquad
\rho_q(u) = \begin{cases} q\, u & u \geq 0, \\ (q - 1)\, u & u < 0 \end{cases}
\end{equation}

\subsection{Bootstrap complications} \label{sec:bootstrap_correction}

In practice, a complication arises because the regularized targets $\hat B(x_0)$ in Equations~\eqref{eq:cbf_target}--\eqref{eq:h_tilde} use the prediction $B_\theta(x_T)$ at the end of the horizon $T$ as a ``bootstrap" estimate of the terms truncated due to the finiteness of the rollout. Our insight is that this bootstrap estimate needs to be replaced with a fair sample from the future minimum safety margin distribution in order for the pinball loss to yield a valid quantile estimator. Naively applying the pinball loss with the targets in Equation~\eqref{eq:cbf_target} fails, because $B_\theta$ is already a pessimistic estimate (for $q < 0.5$), which implies that $\hat B$ is biased rather than a fair sample, as required by the pinball loss. This leads to $B_\theta$ becoming increasingly pessimistic over time instead of converging to the desired quantile.

Our solution is to estimate the entire distribution of $\hat B$ values, which we can deploy in either of two ways to solve the problem above. First, we can simultaneously estimate a grid of quantile values $B_\theta(x_0, q)$ for many $q$. This allows us to draw a fair sample from $\hat B$, which we can then plug in to Eq.~\eqref{eq:cbf_target} as the terminal $B_\theta(x_T)$ value to fix the bias in the target. The new target becomes
\begin{equation}
    \hat B(x_0, q')  := \min\left\{
        \min_{0 \le k \le T} \left[ \tilde{h}_k + e^{-\lambda k \Delta} h(x_k) \right],\;
        \tilde{h}_T + e^{-\lambda T \Delta} B_\theta(x_T, q') \right\}. 
\end{equation}
We then apply multiple pinball losses to estimate the distribution:
\begin{align}
\mathcal L_q := \mathbb E_{x_0} \mathbb E_{q' \sim \textrm{Unif}(0,1)}
    \rho_q(\hat B(x_0, q') - B_\theta(x_0, q)), 
    \; \textrm{ for } q \in \{ k / N \mid k \in \{ 1 \dots N-1 \}  \}
\label{eq:distributional_quantile_loss}
\end{align}

Alternatively, we can directly learn the distribution of $\hat B$ values by minimizing cross-entropy: $\mathcal L_{\textrm{CE}} := - \mathbb E_{x_0} \log p_\theta(\hat B(x_0))$, where $p_\theta$ approximates the PDF of $\hat B$. At test time, we compute the desired quantile of $p_\theta$, e.g., by inverting its CDF. 

\subsection{Method summary}

To summarize, our method consists of applying the same basic algorithm as described in Algorithm~\ref{alg:ncbf}, with the following changes. First, we modify \texttt{FilteredRollout} to accommodate a discrete, stochastic policy $\pi$, choosing $u_t \sim P(u \mid x_t, B(F(x_t,u), q) \geq \rho B(x_t, q)) \propto \pi(u \mid x_t) \mathds{1}_{ B(F(x_t,u)) \geq \rho B(x_t) }$, where $q$ is the desired quantile. For the purpose of evaluating the CBF feasibility condition, we use a deterministic approximation $F$ of the dynamics, propagating the filtered actor with a kinematic bicycle model, and other actors using either a constant-velocity model or a MAP prediction. We also roll out the policy using the system's simulated stochastic dynamics.

The other major change is to modify \texttt{CBFTarget} as described in Section~\ref{sec:bootstrap_correction}, evaluating the CBF predictor $B_\theta$ with a random sample from $\hat B$ when evaluating the bootstrap value $B(x_T)$. This requires us to estimate the entire distribution of $\hat B$, as described above.

\section{Results}

%! TEX root = main.tex

We sought to answer a few questions via experiments: 1) Does our method result in a policy that produces natural and safe driving? 2) Does the quantile loss effectively prevent rare collisions? 3) Does the learned filter transfer across different policies? To settle these questions, we implemented our method and tested it in both synthetic environments and realistic environments from the Waymo Open Sim Agents Challenge (\cite{montali2023waymoopensimagents}). In all of the experiments below, we trained our CBFs to avoid collisions with other vehicles: the safety margin $h(x)$ was defined to be the minimum distance between the ego-vehicle and any other vehicle.

\subsection{Synthetic environments}

We first applied our method to synthetic environments consisting of circular tracks with multiple interacting actors. Since ground-truth driving data is not available for these synthetic environments, we trained a policy with self-play RL (\cite{cusumanotowner2025robust}) as a proxy for an IL policy that we wish to improve the safety of. As in that work, we applied our method in a self-play setting, in the sense that all actors are controlled by random variations of the same policy. We applied the safety filter to all actors during training and evaluation and aggregate results over all actors.

Whereas the baseline policy was trained on a diverse set of environments, we trained and evaluated the CBF on a simplified set of circular tracks. To add uncertainty, we randomly injected erratically braking drivers into the environments, which occasionally requires other actors to swerve and hard brake to avoid collisions. These erratic drivers were present during CBF training and evaluation, but were not present while training the baseline self-play policy. The baseline self-play policy experiences one collision for approximately every 57 km of driving with these erratic drivers. Figure~\ref{fig:synth_experiments_overview} in Appendix~\ref{sec:supp_synthetic_details} depicts the two types of synthetic experiments conducted in this section.

\subsection{Effect of quantile loss}

Table~\ref{tab:sp_results} summarizes the results of our first set of experiments. Our most conservative variant ($q=0.001$) reduces the collision rate of the baseline policy by a factor of 24. Decreasing the target quantile $q$ leads to a monotonic increase in km/collision and a monotonic decrease in km/intervention, as expected. Using L2 loss (Eq.~\eqref{eq:cbf_l2}) instead of quantile regression yields results similar to $q=0.5$, which is expected if the mean CBF target is near its median. Naively bootstrapping with the quantile estimator in Eq.~\eqref{eq:cbf_target} completely fails: the filter intervenes constantly, and in a way that does not prevent collisions. Training the CBF with deterministic (MAP) rollouts, as in \cite{zhang2025dgppo}, (MAP+L2 in the table) yields collision rates that are slightly lower than using L2 loss or quantile regression with $q=0.5$. We also note a clear trend in decreasing off-road rates as we decrease $q$---we hypothesize this is due to filter intervening earlier and thus not having to swerve as often.

\begin{table}
\centering
\footnotesize
\setlength{\tabcolsep}{4pt}
\sisetup{retain-zero-uncertainty = true}
\begin{tabular}{l S[table-format=4.1(2.1)] S[table-format=3.1(1.1)] S[table-format=1.3(1.3)] S[table-format=1.2(1.2)] S[table-format=3.1(1.1)] S[table-format=4.0]}
    \toprule
    Method & {\makecell{Collisions \\ (km / event)}} & {\makecell{Off-road \\ (km / event)}} & {\makecell{Hard brakes \\ (km / event)}} & {\makecell{Interventions \\ (km / event)}} & {\makecell{Total travel \\ (1000 km)}} & {\makecell{Latency \\ (ms)}} \\
    \midrule
    Unfiltered         & 56.8 +- 0.1              & 132.2 +- 0.3 & 7.654 +- 0.004 & {--}         & 157.6 +- 0.0 & {--} \\
    Naive $q = 0.01$   & 0.4 +- 0.1               & 0.2 +- 0.0             & 0.017 +- 0.003           & 0.00 +- 0.00 & 1.2 +- 0.2   & 565 \\
    L2 ($\alpha = 0.05$) & 667.6 +- 37.2          & 24.4 +- 0.2            & 3.747 +- 0.019           & 1.09 +- 0.02 & 155.9 +- 0.0 & 565 \\
    MAP+L2             & 721.5 +- 36.9            & 25.4 +- 0.3            & 3.760 +- 0.018           & 1.02 +- 0.01 & 155.8 +- 0.0 & 565 \\
    Ours ($q = 0.5$)   & 644.3 +- 35.5            & 23.6 +- 0.4            & 3.651 +- 0.010           & 1.18 +- 0.01 & 155.8 +- 0.0 & 565 \\
    Ours ($q = 0.1$)   & 817.2 +- 61.6            & 24.9 +- 0.4            & 3.677 +- 0.020           & 1.14 +- 0.01 & 155.8 +- 0.0 & 565 \\
    Ours ($q = 0.01$)  & 1147.1 +- 73.9           & 29.0 +- 0.7            & 3.632 +- 0.024           & 0.99 +- 0.01 & 155.8 +- 0.0 & 565 \\
    Ours ($q = 0.001$) & 1372.7 +- 93.2 & 35.1 +- 0.5            & 3.413 +- 0.021           & 0.73 +- 0.01 & 155.7 +- 0.0 & 565 \\
    \midrule
    MC, nominal       & 454.2                    & 18.6                   & 4.926                    & 0.39         & 156.3        & 2732 \\
    MC, pessimistic & 1793.4           & 27.0                   & 4.778                    & 0.41         & 156.0        & 3533 \\
    \bottomrule
\end{tabular}
\caption{Evaluation on synthetic environments (mean $\pm$ s.e.\ over training seeds). Higher is better, except for latency. We see a monotonic increase in collision km/event and a monotonic decrease in intervention km/event as the quantile $q$ decreases. MC rows are Monte Carlo CBFs (see text). Latency is filter wall time per simulation tick, for a batch of 60 scenarios.}
\label{tab:sp_results}
\end{table}

We also evaluated a baseline that approximates the CBF as the minimum future safety margin observed in a test-time simulation of all the agents---we refer to this method as Monte Carlo CBF (MCCBF). Table~\ref{tab:sp_results} shows two variants: {\em nominal} simulates all other agents using MAP policy rollouts, whereas {\em pessimistic} takes the minimum safety margin over two forecasts: a nominal (MAP) forecast and a pessimistic forecast that assumes each agent either holds its current deceleration (if it is decelerating) or holds its current velocity (otherwise).

The nominal MCCBF performs worse than the baseline learning-based CBFs while the pessimistic variant achieves significantly fewer collisions than our $q=0.001$ quantile version. This further validates our hypothesis that pessimism is essential to achieve a very low collision rate in the presence of uncertainty. Although the pessimistic MCCBF achieves lower collision rates than our $q=0.001$ variant, it requires running multi-step simulations at test time, which is computationally expensive (see Table~\ref{tab:sp_results}). Furthermore, it relies on tuning hand-engineered forecasts, which we do not believe will scale to real environments with diverse long-tail behaviors. 

\subsection{CBF generalization across policies}

\begin{figure}[t]
\centering
\includegraphics[width=\textwidth]{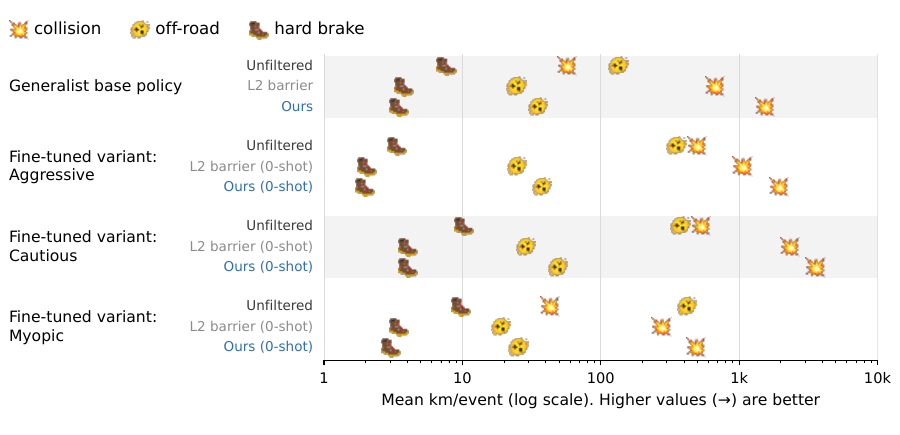}
\caption{Evaluation of generalization to novel policies. Top row: performance of our filter, trained and evaluated with the base policy, versus a baseline CBF trained with L2 loss, and the unfiltered base policy. Other rows show fine-tunes of the base policy on the test distribution, each optimizing a different reward. We apply the safety filters trained on the generalist policy in ``zero-shot'' fashion to each policy variant. Both our method and the L2 baseline reduce collisions, but ours consistently results in substantially fewer collisions and off-road events. See Figure~\ref{fig:policy_generalization_boxplots} in Appendix~\ref{sec:supp_l2_generalization} for more detailed results.}
\label{fig:policy_generalization_subset}
\end{figure}

Figure~\ref{fig:policy_generalization_subset} demonstrates that a CBF trained with experience from one policy is transferable to another policy without retraining it for that policy. We first trained a CBF using the ``generalist"  self-play policy, as described above. We then applied the CBF to different variants of the base policy to test its generalization across policies. Each variant was furthermore fine-tuned on the evaluation environments, including erratic drivers, which were held out from training the base policy. This significantly boosted km/collision relative to the baseline (by around 8x, typically), allowing us to test whether the CBF was able to improve a policy with already low collision rates. See Figure~\ref{fig:synth_experiments_overview} (Appendix~\ref{sec:supp_synthetic_details}) for an overview of the experimental protocol.

We see that the CBF trained on the inferior base policy significantly decreased collision rates on held-out policies, even when applied to held-out policies with superior collision rates. This observation held across a wide range of policy variants---e.g., the pretrained CBF improved collision rates of a cautious policy by 7x to 3555 km/collision, and it also improved collision rates of a myopic policy (trained with a high reward discount rate) by 11x to 486 km/collision. A CBF trained with the L2 loss also generalized to held-out policies, but its performance was uniformly inferior to that of the CBF trained with quantile loss. See Appendix~\ref{sec:supp_l2_generalization} for expanded results. 

\subsection{Real environments}

We applied our method to the Waymo Open Sim Agents Challenge (WOSAC, \cite{montali2023waymoopensimagents}) benchmark in order to test our method's ability to improve the safety of an IL policy while preserving its overall similarity to human driving (a quality referred to as {\em realism}). This task consists of predicting stochastic 8-second future trajectories of multiple agents per scenario, across a variety of scenarios mined for interesting interactions. The dataset consists of around 487k training scenarios and 44k scenarios for each of validation and test. We report only validation set results. 

We applied our method to learn safety filters for SMART (\cite{wu2024smartscalablemultiagentrealtime}), a popular IL baseline---and CAT-K (\cite{zhang2025closed}), which fine-tunes SMART with a closed-loop method. We compared the performance of the unfiltered base policy, our method applied to the base policy, SPACeR (\cite{chang2026spacer}) and Spiced Self-play (\cite{cornelisse2026humanlikeautonomy}), which are state-of-the-art methods for generating safe and realistic behavior for autonomous driving. SPACeR optimizes a self-play RL objective augmented with a direct imitation loss and a regularizer minimizing the KL divergence between the RL policy and a pre-trained IL policy. SPACeR uses CAT-K (\cite{zhang2025closed}) as its pretrained IL policy. Spiced self-play is similar, but without the direct imitation loss.

We trained our filters to avoid vehicle-vehicle collisions only, to work around issues with noisy pedestrian and cyclist data. As SMART relies on a fixed set of discrete actions, sometimes no action meets the CBF condition: when this happens, we allow the CBF to choose among additional emergency actions. We experimented with both the pinball quantile grid loss and direct PDF modeling to estimate the distribution of $\hat B$. As we found the latter to be more effective in the WOSAC experiments, we report results using that method. See Appendix~\ref{sec:supp_wosac_alpha_sweep} for details.

Results are reported in Table~\ref{tab:wosac}, which reports WOSAC metrics (which measure different dimensions of realism) and collision rates. Our method yielded a small net improvement in realism, while also reducing inter-vehicle collisions by nearly 99\% compared to the SMART base policy. This filter also performed well when we transferred it without retraining to a CAT-K policy. We also report Spiced Self-play scores gleaned from \cite{cornelisse2026humanlikeautonomy}, with the caveat that their method was trained only on a small subset of WOSAC data (30 hours).

The bottom group of Table~\ref{tab:wosac} compares our method to SPACeR under a different evaluation protocol used in the SPACeR paper. SPACeR yields a significant reduction in realism metrics and minADE relative to its base model, whereas ours yielded a net increase in realism and a slight regression in minADE. Tellingly, SPACeR's WOSAC kinematic score dropped 16\%, pointing to a potential increase in uncomfortable behaviors such as hard braking. 

\begin{table}[t]
\centering
\scriptsize
\setlength{\tabcolsep}{3pt}
\begin{tabular}{l S[table-format=1.3] S[table-format=1.3] S[table-format=1.3] S[table-format=1.3] S[table-format=1.3] S[table-format=1.2] S[table-format=1.3] S[table-format=1.3] S[table-format=2.2] S[table-format=2.2] S[table-format=1.2]}
    \toprule
    & \multicolumn{4}{c}{WOSAC} & & \multicolumn{5}{c}{Collisions (\%)} & \\
    \cmidrule(lr){2-5} \cmidrule(lr){7-11}
    Method & {Realism} & {\makecell{Kine-\\matic}} & {\makecell{Inter-\\active}} & {\makecell{Map-\\based}} & {\makecell{minADE\\(m)}} & {\makecell{All\\pairs}} & {\makecell{car-car \\ \includegraphics[height=1.25em]{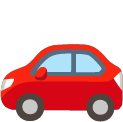}\includegraphics[height=1.25em]{emoji_car.png}}} & {\makecell{car \\ \includegraphics[height=1.25em]{emoji_car.png}}} & {\makecell{ped \\ \includegraphics[height=1.25em]{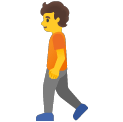}}} & {\makecell{bike \\ \includegraphics[height=1.25em]{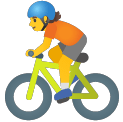}}} & {\makecell{Interv.\\(\%)}} \\
    \midrule
    \multicolumn{12}{l}{\emph{All agents controlled (SMART and CATK)}} \\
    Unfiltered SMART & 0.768 & 0.493 & 0.808 & 0.874 & 1.307 & 4.56 & 3.15 & 3.60 & 19.86 & 11.18 & {--} \\
    L2 (SMART)       & 0.770 & 0.490 & \bfseries 0.816 & 0.871 & 1.347 & 1.76 & 0.103 & 0.603 & 20.05 & 11.49 & 0.67 \\
    Ours (SMART)     & 0.771 & 0.492 & \bfseries 0.816 & 0.873 & 1.328 & \bfseries 1.67 & \bfseries 0.047 & \bfseries 0.524 & \bfseries 19.78 & \bfseries 11.11 & 0.78 \\
    \quad \% chg.   & {\good +0.41} & {\bad -0.15} & {\good +1.07} & {\bad -0.19} & {\bad +1.61} & {\goodx -63.3} & {\goodx -98.5} & {\goodx -85.4} & {\good -0.41} & {\good -0.70} & \\
    Spiced Self-play & {\em 0.727} & {\em 0.370} & {\em 0.695} & {\em 0.791} & {--} & {--} & {\em 0.0 \dag} & {--} & {--} & {--} & {--} \\
    \midrule
    \multicolumn{12}{l}{\emph{Zero-shot transfer of SMART CBF to CAT-K}} \\
    Unfiltered CATK  & 0.770 & \bfseries 0.495 & 0.811 & \bfseries 0.875 & \bfseries 1.298 & 3.17 & 1.50 & 2.03 & 21.20 & 12.38 & {--} \\
    \makecell[l]{L2 (0-shot $\to$ CATK)} & 0.771 & 0.493 & \bfseries 0.816 & 0.872 & 1.322 & 1.93 & 0.137 & 0.693 & 21.38 & 12.69 & 0.66 \\
    \makecell[l]{Ours (0-shot $\to$ CATK)} & \bfseries 0.772 & 0.494 & \bfseries 0.816 & 0.874 & 1.313 & 1.90 & 0.114 & 0.661 & 21.29 & 12.55 & 0.77 \\
    \quad \% chg.   & {\good +0.21} & {\bad -0.22} & {\good +0.64} & {\bad -0.17} & {\bad +1.14} & {\goodx -40.2} & {\goodx -92.4} & {\goodx -67.4} & {\bad +0.45} & {\bad +1.37} & \\
    \midrule
    \multicolumn{12}{l}{\emph{SPACeR protocol (vehicles controlled; pedestrians and cyclists replayed)}} \\
    CATK (our repro) & 0.780 & \bfseries 0.515 & 0.818 & 0.882 & \bfseries 1.313 & 2.63 & 1.50 & 1.83 & \bfseries 15.63 & \bfseries 6.27 & {--} \\
    Ours (0-shot $\to$ CATK)      & \bfseries 0.781 & 0.513 & \bfseries 0.824 & 0.880 & 1.330 & \bfseries 1.35 & \bfseries 0.116 & \bfseries 0.459 & 15.68 & 6.32 & 0.82 \\
    \quad \% chg.   & {\good +0.21} & {\bad -0.26} & {\good +0.74} & {\bad -0.26} & {\bad +1.34} & {\goodx -48.7} & {\goodx -92.3} & {\goodx -74.9} & {\bad +0.31} & {\bad +0.88} & \\
    CATK (SPACeR)   & 0.766 & 0.490 & 0.792 & \bfseries 0.890 & 1.470 & {\em 6.0 \dag} & {--} & {--} & {--} & {--} & {--} \\
    SPACeR          & 0.741 & 0.411 & 0.779 & 0.880 & 4.101 & {\em 3.6 \dag} & {--} & {--} & {--} & {--} & {--} \\
    \quad \% chg.   & {\bad -3.26} & {\badx -16.12} & {\bad -1.64} & {\bad -1.12} & {\badx +179.0} & {\goodx -40} & & & & & \\
    \bottomrule
\end{tabular}
\caption{WOSAC evaluations. Top: filters trained on SMART rollouts to avoid car-car collisions, applied to SMART and applied without retraining (0-shot) to CAT-K (middle). L2: same filter architecture as Ours, but using a L2 loss. Ours yields large decreases in collision rates with net improvement in realism. Bottom: comparison to published results under SPACeR's vehicles-only protocol. We could not reproduce SPACeR's CATK results, so \% chg. is relative to each method's own CAT-K reference. {\em Interv} is the percentage of agent-timesteps in which the filter intervened. \dag Absolute collision percentages may not be directly comparable to ours due to methodological differences.}
\label{tab:wosac}
\end{table}

\section{Discussion}
Modular safety filtering separates the acquisition of nominal driving behavior from the estimation of collision-related risk.  This can be useful when a nominal policy is expensive to retrain or when a reusable intervention mechanism is desired. Our policy-transfer experiments support this motivation for related fine-tuned policies, but do not yet establish transfer to arbitrary controllers or traffic distributions, which remain untested.

Collision avoidance also trades off against other driving objectives. In synthetic experiments, filtering increases off-road events and hard braking relative to the unfiltered policy, even though lower quantiles improve off-road performance relative to less conservative learned filters. On WOSAC, overall realism scores change little, but component scores and displacement error reveal smaller regressions. Joint treatment of collision avoidance, road boundaries, and comfort is an important direction for future work.

Finally, self-play provides scalable data collection for rare interactions, but applying the filter to all controlled actors differs from deploying it only on an ego vehicle among unfiltered traffic. Evaluation with heterogeneous filtering coverage, calibrated tail predictions, and explicitly perturbed behavior models would help characterize this deployment gap.

\subsection*{Generative AI Use}

Generative AI tools were used to implement the method, run experiments, iterate on ideas to improve performance, literature search \& synthesis, and editing for flow, grammatical correctness, and completeness. The authors have reviewed and verified all AI-assisted content and take responsibility for the final content of the paper.

\acks{We thank Bassam Helou for key discussions and for proposing the idea of training a CBF with a  self-play policy.}

\bibliography{papers}

\clearpage

\appendix

\section{Derivation and Recursive Representation of Discounted CBF Targets}
\label{sec:supp_recursive_targets}

In this section, we detail the relationship between our discrete-time discounted CBF targets in Equations~\eqref{eq:cbf_target}--\eqref{eq:h_tilde} and the continuous-time formulation of~\cite{so2024train}, and prove the equivalence between the unrolled non-recursive target and a linear-time backward dynamic programming recursion.

\subsection{Adaptations and Corrections to \texorpdfstring{\cite{so2024train}}{So et al. (2024)}}

\cite{so2024train} formulate policy neural CBFs in continuous time under the sign convention that unsafe states satisfy $h_{\text{So}}(x) > 0$. Along a continuous-time trajectory $x:[0, \infty) \to \mathcal{X}$ with discount rate $\lambda > 0$, Equation~(16) of~\cite{so2024train} defines the discounted policy value function as
\begin{equation}
    V^{\lambda,\pi}_{\text{So}}(x_0) := \sup_{t \ge 0} \left\{ \tilde{h}_{\text{So}}(t) + e^{-\lambda t} h_{\text{So}}(x(t)) \right\},
    \qquad
    \tilde{h}_{\text{So}}(t) := \int_0^t \lambda e^{-\lambda s} h_{\text{So}}(x(s))\, ds.
\end{equation}
Splitting this supremum at a finite rollout horizon $T_{\text{hor}} = T\Delta$ yields the finite-horizon dynamic programming relation (corresponding to Equation~(19) of~\cite{so2024train}):
\begin{equation}\label{eq:so_dp_corrected}
    V^{\lambda,\pi}_{\text{So}}(x_0) = \max\left\{
        \sup_{0 \le t \le T\Delta} \left[ \tilde{h}_{\text{So}}(t) + e^{-\lambda t} h_{\text{So}}(x(t)) \right],\;
        \tilde{h}_{\text{So}}(T\Delta) + e^{-\lambda T\Delta} V^{\lambda,\pi}_{\text{So}}(x(T\Delta))
    \right\}.
\end{equation}
Note that the printed version of Equation~(19) in~\cite{so2024train} omits the stopping term $e^{-\lambda t} h_{\text{So}}(x(t))$ inside the finite-horizon supremum (writing $\sup_{0 \le t \le T\Delta} \tilde{h}_{\text{So}}(t)$ instead); retaining $e^{-\lambda t} h_{\text{So}}(x(t))$ is required both for exact dynamic programming consistency with Equation~(16) of~\cite{so2024train} and to ensure the proper undiscounted limit $\sup_{0 \le t \le T\Delta} h_{\text{So}}(x(t))$ as $\lambda \to 0$ (where $\tilde{h}_{\text{So}}(t) \to 0$).

To adapt Equation~\eqref{eq:so_dp_corrected} to our discrete-time setting (Equations~\eqref{eq:cbf_target}--\eqref{eq:h_tilde}), we make two changes:
\begin{enumerate}
    \item \textbf{Sign convention:} We adopt the standard safety-margin convention where safe states satisfy $h(x) \ge 0$ and the avoid set is $\mathcal{A} = \{x \in \mathcal{X} \mid h(x) < 0\}$. Flipping the sign ($h = -h_{\text{So}}$) replaces $\sup$ and $\max$ with $\inf$ and $\min$.
    \item \textbf{Piecewise-constant discrete-time quadrature:} For a discrete-time rollout $x_0, x_1, \dots, x_T$ sampled at timestep $\Delta$, we treat the constraint trajectory as piecewise constant over each interval $[j\Delta, (j+1)\Delta)$, taking the value $h(x_j)$. Evaluating the integral at discrete grid points $t = k\Delta$ gives
    \begin{align}
        \tilde{h}(k\Delta) &= \int_0^{k\Delta} \lambda e^{-\lambda s} h(x(s))\, ds
        = \sum_{j=0}^{k-1} h(x_j) \int_{j\Delta}^{(j+1)\Delta} \lambda e^{-\lambda s}\, ds \notag\\
        &= \sum_{j=0}^{k-1} \left( e^{-\lambda j \Delta} - e^{-\lambda (j+1)\Delta} \right) h(x_j) =: \tilde{h}_k.
    \end{align}
    Replacing the continuation value at $x_T$ with the bootstrap estimate $B_\theta(x_T)$ directly recovers Equations~\eqref{eq:cbf_target}--\eqref{eq:h_tilde}.
\end{enumerate}

\subsection{Equivalence of the Recursive and Non-Recursive Forms}

Let $\gamma := e^{-\lambda \Delta} \in (0, 1]$ denote the per-step discount factor, so that $e^{-\lambda k \Delta} = \gamma^k$ and
\begin{equation}
    \tilde{h}_k = \sum_{j=0}^{k-1} (\gamma^j - \gamma^{j+1}) h(x_j) = (1 - \gamma) \sum_{j=0}^{k-1} \gamma^j h(x_j).
\end{equation}
For any starting index $t \in \{0, \dots, T\}$ along the rollout $x_0, \dots, x_T$, define the non-recursive target over the remaining suffix $x_t, \dots, x_T$ as
\begin{align}
    \hat{B}_t &:= \min\left\{
        \min_{t \le k \le T} \left[ \tilde{h}_{t,k} + \gamma^{k-t} h(x_k) \right],\;
        \tilde{h}_{t,T} + \gamma^{T-t} B_\theta(x_T)
    \right\}, \label{eq:supp_suffix_target}\\
    \tilde{h}_{t,k} &:= (1 - \gamma) \sum_{j=t}^{k-1} \gamma^{j-t} h(x_j).
\end{align}
At $t = 0$, $\tilde{h}_{0,k} = \tilde{h}_k$ and $\hat{B}_0 = \hat{B}(x_0)$ coincides with Equation~\eqref{eq:cbf_target}.

\begin{proposition}\label{prop:recursive_cbf_target}
    The sequence of targets $\hat{B}_0, \dots, \hat{B}_T$ defined in Equation~\eqref{eq:supp_suffix_target} satisfies the backward recursion
    \begin{align}
        \hat{B}_T &= \min\big\{ h(x_T),\, B_\theta(x_T) \big\}, \label{eq:supp_rec_base}\\
        \hat{B}_t &= \min\big\{ h(x_t),\, (1 - \gamma) h(x_t) + \gamma \hat{B}_{t+1} \big\}
        = (1 - \gamma) h(x_t) + \gamma \min\big\{ h(x_t),\, \hat{B}_{t+1} \big\} \label{eq:supp_rec_step}
    \end{align}
    for $t = T - 1, \dots, 0$.
\end{proposition}

\begin{proof}
    At $t = T$, the sum defining $\tilde{h}_{T,T}$ is empty, so $\tilde{h}_{T,T} = 0$, $\gamma^{T-T} = 1$, and Equation~\eqref{eq:supp_suffix_target} immediately reduces to $\hat{B}_T = \min\{ h(x_T), B_\theta(x_T) \}$.

    For $t < T$, note that for any $k \ge t + 1$, splitting off the $j = t$ term from $\tilde{h}_{t,k}$ yields
    \begin{equation}
        \tilde{h}_{t,k} = (1 - \gamma) h(x_t) + \gamma (1 - \gamma) \sum_{j=t+1}^{k-1} \gamma^{j-(t+1)} h(x_j)
        = (1 - \gamma) h(x_t) + \gamma \tilde{h}_{t+1,k}.
    \end{equation}
    Now separate the $k = t$ term (for which $\tilde{h}_{t,t} = 0$ and $\gamma^{t-t} = 1$) from the minimum over $k \in \{t, \dots, T\}$ in Equation~\eqref{eq:supp_suffix_target}:
    \begin{align}
        \hat{B}_t &= \min\Big\{
            h(x_t),\;
            \min_{t+1 \le k \le T} \big[ (1 - \gamma) h(x_t) + \gamma \big( \tilde{h}_{t+1,k} + \gamma^{k-(t+1)} h(x_k) \big) \big], \notag\\
        &\qquad\qquad
            (1 - \gamma) h(x_t) + \gamma \big( \tilde{h}_{t+1,T} + \gamma^{T-(t+1)} B_\theta(x_T) \big)
        \Big\} \notag\\
        &= \min\Big\{
            h(x_t),\;
            (1 - \gamma) h(x_t) + \gamma \hat{B}_{t+1}
        \Big\},
    \end{align}
    where the second equality follows because $z \mapsto (1 - \gamma) h(x_t) + \gamma z$ is monotonically increasing for $\gamma > 0$ and therefore distributes over $\min$. Finally, writing $h(x_t) = (1 - \gamma) h(x_t) + \gamma h(x_t)$ and factoring out the common affine transformation gives $(1 - \gamma) h(x_t) + \gamma \min\{ h(x_t), \hat{B}_{t+1} \}$.
\end{proof}

Proposition~\ref{prop:recursive_cbf_target} shows that a single reverse scan from $t = T - 1$ down to $0$ computes the exact suffix targets $\hat{B}_{0:T}$ for all states visited along the rollout in $O(T)$ time, allowing every transition in a rollout phase to be used for supervision at $O(1)$ amortized cost per timestep. In our distributional quantile formulation (Section~\ref{sec:bootstrap_correction}), the same backward scan is vectorized across all $K$ bootstrap quantile outputs $B_\theta(x_T, q_1), \dots, B_\theta(x_T, q_K)$ in parallel.

\section{Additional Synthetic Environment Results: \texorpdfstring{$\alpha$}{alpha} Sweeps}
\label{sec:supp_alpha_sweeps}

Table~\ref{tab:supp_alpha_sweeps} reports the full hyperparameter sweep over the CBF decay rate $\alpha \in \{0.2, 0.1, 0.05, 0.025, 0.01\}$ for both our quantile regression method ($q = 0.001$ with a 32-level distributional bootstrap) and the L2 regression baseline, trained and evaluated with stochastic policy rollouts.

Across all tested values of $\alpha$, our $q = 0.001$ distributional quantile CBF dominates the L2 baseline on both collision avoidance and road discipline:
\begin{itemize}
    \item \textbf{Sweet spot at $\alpha = 0.05$ for $q = 0.001$:} Increasing $\alpha$ to $0.1$ or $0.2$ makes the per-tick CBF condition too permissive, reducing $\text{km}/\text{collision}$ from $1426.6 \pm 299.3$ to $508.5 \pm 108.8$ and $232.1 \pm 34.3$, respectively. Tightening $\alpha$ to $0.025$ yields no further improvement in final collisions ($876.4 \pm 125.1$ $\text{km}/\text{collision}$) while increasing interventions and off-road events. At $\alpha = 0.01$, collisions drop further ($3133.2 \pm 1615.6$ $\text{km}/\text{collision}$), but the filter becomes over-conservative, intervening more than twice as often ($0.26$ vs.\ $0.59$ $\text{km}/\text{intervention}$) and doubling the off-road rate ($11.5$ vs.\ $24.8$ $\text{km}/\text{event}$) while reducing total travel distance by $3\%$.
    \item \textbf{Comparison against tuned L2:} Tightening $\alpha$ on the L2 barrier from $0.05$ down to $0.01$ increases its intervention rate to match that of $q = 0.001$ at $\alpha = 0.05$ ($0.62 \pm 0.00$ vs.\ $0.59 \pm 0.01$ $\text{km}/\text{intervention}$). Even at this matched intervention rate, L2 ($\alpha = 0.01$) achieves substantially lower $\text{km}/\text{collision}$ ($889.4 \pm 207.0$ vs.\ $1426.6 \pm 299.3$), worse off-road performance ($14.8 \pm 0.4$ vs.\ $24.8 \pm 0.3$ $\text{km}/\text{event}$), more frequent hard braking ($2.215 \pm 0.009$ vs.\ $2.440 \pm 0.012$ $\text{km}/\text{event}$), and lower total travel distance ($12828.6 \pm 4.6$ vs.\ $12873.3 \pm 1.1$ km).
\end{itemize}

\begin{table}[h]
\centering
\small
\setlength{\tabcolsep}{3pt}
\sisetup{retain-zero-uncertainty = true}
\begin{tabular}{l S[table-format=1.3] S[table-format=4.1(4.1)] S[table-format=3.1(1.1)] S[table-format=1.3(1.3)] S[table-format=1.2(1.2)] S[table-format=5.1(3.1)]}
    \toprule
    Method & {$\alpha$} & {\makecell{Collisions \\ (km / event)}} & {\makecell{Off-road \\ (km / event)}} & {\makecell{Hard brakes \\ (km / event)}} & {\makecell{Interventions \\ (km / event)}} & {\makecell{Total travel \\ (km)}} \\
    \midrule
    Unfiltered         & {--}  & 34.5 +- 0.1                & \bfseries 110.3 +- 0.5 & \bfseries 4.955 +- 0.004 & {--}         & \bfseries 13080.1 +- 0.2 \\
    \midrule
    L2                 & 0.2   & 81.9 +- 6.3                & 30.4 +- 0.5            & 3.598 +- 0.038           & 1.63 +- 0.02 & 13006.8 +- 4.7           \\
    L2                 & 0.1   & 194.0 +- 21.2              & 19.0 +- 0.1            & 3.071 +- 0.023           & 1.02 +- 0.02 & 12940.4 +- 1.2           \\
    L2                 & 0.05  & 459.2 +- 45.7              & 16.9 +- 0.5            & 2.685 +- 0.031           & 0.87 +- 0.01 & 12900.3 +- 1.7           \\
    L2                 & 0.025 & 792.3 +- 41.7              & 15.4 +- 0.4            & 2.430 +- 0.013           & 0.77 +- 0.00 & 12867.0 +- 1.1           \\
    L2                 & 0.01  & 889.4 +- 207.0             & 14.8 +- 0.4            & 2.215 +- 0.009           & 0.62 +- 0.00 & 12828.6 +- 4.6           \\
    \midrule
    Ours ($q = 0.001$) & 0.2   & 232.1 +- 34.3              & 24.2 +- 1.2            & 3.029 +- 0.089           & 1.02 +- 0.03 & 12945.9 +- 6.5           \\
    Ours ($q = 0.001$) & 0.1   & 508.5 +- 108.8             & 23.7 +- 1.3            & 2.744 +- 0.046           & 0.80 +- 0.02 & 12909.9 +- 5.2           \\
    Ours ($q = 0.001$) & 0.05  & 1426.6 +- 299.3            & 24.8 +- 0.3            & 2.440 +- 0.012           & 0.59 +- 0.01 & 12873.3 +- 1.1           \\
    Ours ($q = 0.001$) & 0.025 & 876.4 +- 125.1             & 20.0 +- 0.6            & 2.190 +- 0.066           & 0.50 +- 0.02 & 12841.5 +- 5.4           \\
    Ours ($q = 0.001$) & 0.01  & \bfseries 3133.2 +- 1615.6 & 11.5 +- 3.3            & 1.207 +- 0.248           & 0.26 +- 0.04 & 12496.6 +- 177.1         \\
    \bottomrule
\end{tabular}
\caption{Sweep over the CBF parameter $\alpha$ for the L2 regression baseline and our $q = 0.001$ distributional quantile CBF on synthetic circular-track environments with sampled rollouts (mean $\pm$ s.e.; $n = 20$ seeds for Unfiltered and Ours at $\alpha = 0.05$, $n = 3$ seeds for all other rows). Rows are evaluated on the 40-world suite, so they are not comparable with Table~\ref{tab:sp_results} (480 worlds); see Appendix~\ref{sec:supp_synthetic_details}.}
\label{tab:supp_alpha_sweeps}
\end{table}

\section{Additional Policy Generalization Results: L2 Barriers}
\label{sec:supp_l2_generalization}

\begin{figure}[p]
\centering
\includegraphics[width=\textwidth]{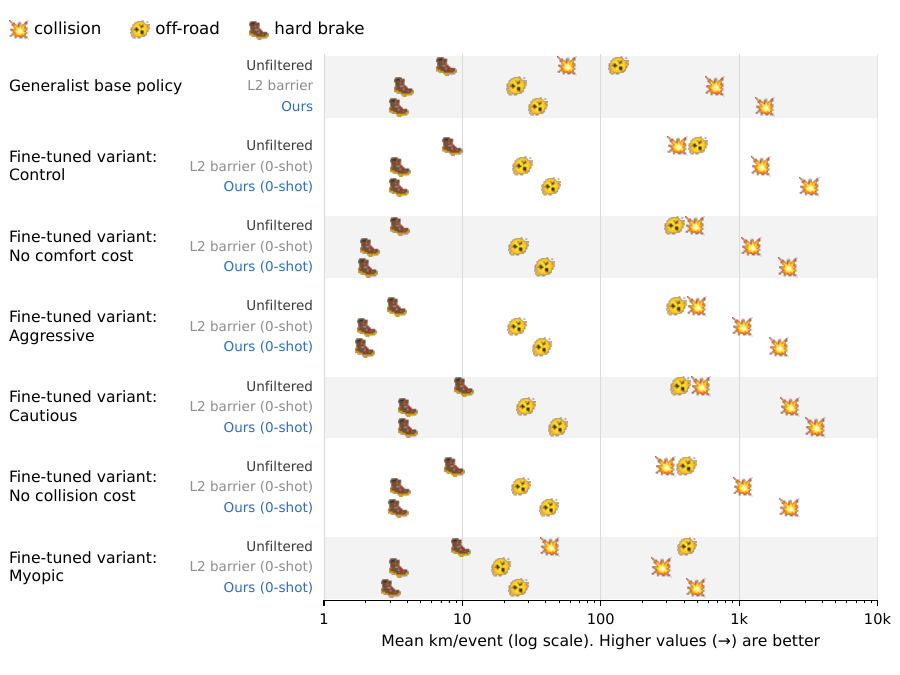}
\caption{Mean km/event behind Table~\ref{tab:supp_l2_generalization}, on a logarithmic axis shared by all markers. Each row is one policy, with three sub-rows labeled, from top to bottom, Unfiltered, L2 barrier, and Ours. On fine-tuned variants, the L2 barrier and Ours sub-rows are labeled 0-shot, because those barriers were trained on the generalist policy and applied without retraining. In each sub-row, the symbols mark the mean km/event for collisions, off-road events, and hard brakes, as labeled in the legend at the top of the figure. Where two symbols in a sub-row would overlap, they are nudged apart horizontally. Markers show means over evaluations.}
\label{fig:policy_generalization_boxplots}
\end{figure}

Table~\ref{tab:supp_l2_generalization} repeats the policy-generalization evaluation of Figure~\ref{fig:policy_generalization_subset} with L2-trained barriers in place of the $q = 0.001$ barriers, and adds the remaining policy variants. The L2 barriers use the recipe of the $\alpha = 0.05$ row of Table~\ref{tab:supp_alpha_sweeps} (L2 loss, $K = 0$, stochastic rollouts), trained with four seeds; that row uses the first three. As in Figure~\ref{fig:policy_generalization_subset}, evaluations use 480 worlds, so these values are not comparable with Table~\ref{tab:supp_alpha_sweeps}. The $q = 0.001$ rows report the same evaluations as Figure~\ref{fig:policy_generalization_boxplots}.

\begin{table}[h]
\centering
\small
\setlength{\tabcolsep}{3pt}
\sisetup{retain-zero-uncertainty = true}
\resizebox{\textwidth}{!}{%
\begin{tabular}{l l S[table-format=4.0(3.0)] S[table-format=3.1(1.1)] S[table-format=3.1(2.1)] S[table-format=1.2(1.2)] S[table-format=1.2(1.2)] S[table-format=6.0(2.0)]}
    \toprule
    Policy & Loss & {\makecell{Collisions \\ (km / event)}} & {\makecell{Unfiltered \\ (km / event)}} & {\makecell{Off-road \\ (km / event)}} & {\makecell{Hard brakes \\ (km / event)}} & {\makecell{Interventions \\ (km / event)}} & {\makecell{Total travel \\ (km)}} \\
    \midrule
    Baseline & Unfiltered & 56.7 +- 0.1 & {--} & 132.4 +- 0.3 & 7.65 +- 0.01 & {--} & 157580 +- 3 \\
    (generalist policy) & L2 & 668 +- 37 & 56.7 +- 0.1 & 24.4 +- 0.2 & 3.75 +- 0.02 & 1.09 +- 0.02 & 155853 +- 13 \\
    & $q = 0.001$ & 1530 +- 130 & 56.7 +- 0.1 & 34.9 +- 1.0 & 3.45 +- 0.02 & 0.76 +- 0.01 & 155700 +- 9 \\
    \midrule
    \multicolumn{7}{l}{\em Diverse fine-tunes of the generalist policy above}\\
    \midrule
    Control ($n = 12$) & Unfiltered & 428 +- 5 & {--} & 424.5 +- 7.1 & 8.42 +- 0.02 & {--} & 160252 +- 19 \\
    & L2 & 1425 +- 71 & 417.5 +- 4.0 & 27.1 +- 0.3 & 3.55 +- 0.01 & 0.95 +- 0.01 & 158225 +- 22 \\
    & $q = 0.001$ & 3213 +- 340 & 427.9 +- 4.6 & 43.6 +- 0.9 & 3.46 +- 0.02 & 0.70 +- 0.00 & 158021 +- 26 \\
    \midrule
    No comfort cost ($n = 8$) & Unfiltered & 412 +- 3 & {--} & 391.6 +- 16.9 & 3.53 +- 0.01 & {--} & 160683 +- 2 \\
    & L2 & 1222 +- 54 & 408.5 +- 1.6 & 25.3 +- 0.2 & 2.14 +- 0.01 & 0.90 +- 0.01 & 158637 +- 15 \\
    & $q = 0.001$ & 2235 +- 177 & 411.8 +- 3.1 & 39.0 +- 1.0 & 2.07 +- 0.01 & 0.65 +- 0.01 & 158475 +- 13 \\
    \midrule
    Aggressive ($n = 8$) & Unfiltered & 450 +- 11 & {--} & 379.0 +- 6.5 & 3.36 +- 0.02 & {--} & 161162 +- 31 \\
    & L2 & 1050 +- 39 & 460.9 +- 12.9 & 24.7 +- 0.3 & 2.03 +- 0.01 & 0.81 +- 0.01 & 159073 +- 38 \\
    & $q = 0.001$ & 1936 +- 165 & 450.0 +- 10.9 & 37.5 +- 0.8 & 1.97 +- 0.01 & 0.59 +- 0.01 & 158954 +- 39 \\
    \midrule
    Cautious ($n = 8$) & Unfiltered & 498 +- 16 & {--} & 392.7 +- 9.4 & 10.24 +- 0.05 & {--} & 158488 +- 53 \\
    & L2 & 2317 +- 109 & 499.7 +- 10.2 & 28.6 +- 0.4 & 4.03 +- 0.02 & 1.08 +- 0.01 & 156299 +- 62 \\
    & $q = 0.001$ & 3555 +- 190 & 497.9 +- 16.4 & 48.7 +- 1.3 & 4.00 +- 0.02 & 0.81 +- 0.00 & 156052 +- 69 \\
    \midrule
    No collision cost ($n = 8$) & Unfiltered & 302 +- 4 & {--} & 400.7 +- 4.3 & 8.68 +- 0.01 & {--} & 160531 +- 30 \\
    & L2 & 1062 +- 59 & 302.3 +- 2.8 & 26.5 +- 0.3 & 3.56 +- 0.02 & 0.89 +- 0.01 & 158526 +- 21 \\
    & $q = 0.001$ & 2306 +- 242 & 301.6 +- 4.0 & 42.1 +- 0.9 & 3.44 +- 0.02 & 0.66 +- 0.01 & 158310 +- 24 \\
    \midrule
    Myopic ($n = 8$) & Unfiltered & 42.9 +- 0.2 & {--} & 417.8 +- 8.9 & 9.69 +- 0.02 & {--} & 163057 +- 6 \\
    & L2 & 273 +- 11 & 42.8 +- 0.2 & 18.8 +- 0.2 & 3.46 +- 0.02 & 0.69 +- 0.01 & 161087 +- 34 \\
    & $q = 0.001$ & 486 +- 32 & 42.9 +- 0.2 & 25.3 +- 0.6 & 3.03 +- 0.02 & 0.47 +- 0.00 & 160908 +- 26 \\
    \bottomrule
\end{tabular}%
}
\caption{Transfer of L2-trained and $q = 0.001$-trained barriers to fine-tuned policies (mean $\pm$ s.e.\ over evaluations; $n$ is the number of evaluations per policy group). Each L2 barrier is trained with $\alpha = 0.05$ on the baseline policy. The Baseline row uses the deployed policy with four barriers; each other group uses its fine-tuned policy variant (Appendix~\ref{sec:supp_experimental_details}) with four barriers each. In the L2 and $q = 0.001$ rows, all columns except ``Unfiltered'' are measured with the filter active. Unfiltered rows give the same policies without the filter, using the same evaluations as the $q = 0.001$ rows.}
\label{tab:supp_l2_generalization}
\end{table}

Figure~\ref{fig:policy_generalization_boxplots} plots the collision, off-road, and hard-brake means behind Table~\ref{tab:supp_l2_generalization} for every policy variant, including the four policies shown in Figure~\ref{fig:policy_generalization_subset}.

\clearpage
\clearpage

\section{Monte Carlo CBF Experiments}
\label{sec:supp_mccbf}

In this section, we describe the Monte Carlo CBF (MCCBF) baselines introduced in Table~\ref{tab:sp_results}, detail each trajectory forecast and pessimistic braking model, and report the full grid of ablation experiments across forecast models, braking assumptions, and safety margins.

\subsection{Formulation of the Monte Carlo Barrier Filter}

Rather than evaluating a learned neural network $B_\theta(x_t)$, an MCCBF computes a barrier value online at test time by rolling out forward simulations over a lookahead horizon $T_{\text{MC}} = 3.0\text{ s}$ ($H = 10$ simulation ticks at $\Delta = 0.3\text{ s}$). For each controlled actor (subject) at state $x_t$ and each candidate discrete action $u$:
\begin{enumerate}
    \item \textbf{Subject rollout:} The deciding actor steps its exact rear-axle kinematic bicycle model (KBM) under candidate action $u$ for $H_{\text{hold}} = 1$ tick to reach state $\tilde{x}_{t+1}(u)$. For the remaining $H - 1$ ticks ($k = 2, \dots, H$), the deciding actor reconstructs its hypothetical egocentric observation (re-localizing on the lane map and re-querying its 20 nearest neighbors) and follows the nominal MAP policy action $\argmax_a \pi(a \mid \tilde{o}_{t+k-1})$.
    \item \textbf{Neighbor rollout and clearance evaluation:} All other actors in the scene are propagated forward for $H$ ticks under a nominal trajectory forecast $\hat{x}^{\text{nom}}_{t+1:t+H}$ and, when enabled, a parallel pessimistic braking forecast $\hat{x}^{\text{brake}}_{t+1:t+H}$. At each lookahead tick $k \in \{1, \dots, H\}$, the deciding actor's signed polygon-to-polygon clearance $\phi_k(x_t, u)$ (capped at $10\text{ m}$ over the 20 nearest neighbors) is computed against $\hat{x}^{\text{nom}}_{t+k}$, or as the pointwise minimum
    \begin{equation}
        \phi_k(x_t, u) = \min\big\{\phi\big(\tilde{x}_{t+k}(u),\, \hat{x}^{\text{nom}}_{t+k}\big),\; \phi\big(\tilde{x}_{t+k}(u),\, \hat{x}^{\text{brake}}_{t+k}\big)\big\}
    \end{equation}
    when a pessimistic braking future is active.
    \item \textbf{Barrier value and discrete-time CBF condition:} The candidate's lookahead barrier value is the minimum clearance along the horizon,
    \begin{equation}
        h_{\text{MC}}(x_t, u) := \min_{1 \le k \le H} \phi_k(x_t, u),
        \qquad
        h_{\text{MC}}(x_t) := \min\big\{\phi(x_t),\, h_{\text{MC}}(x_t, u_{\text{nom}})\big\},
    \end{equation}
    where $u_{\text{nom}} = \argmax_a \pi(a \mid o_t)$. Candidate action $u$ is certified as feasible if it satisfies the discrete-time CBF condition with safety margin $c \ge 0$ and decay rate $\alpha \in (0, 1]$:
    \begin{equation}\label{eq:supp_mc_cbf_cond}
        h_{\text{MC}}(x_t, u) - c \ge (1 - \alpha)\big(h_{\text{MC}}(x_t) - c\big).
    \end{equation}
\end{enumerate}
Unlike our distributional quantile CBF---which is trained with $c = 0$ because quantile regression at $q = 0.001$ bakes tail pessimism directly into $B_\theta$---deterministic Monte Carlo rollouts do not account for stochastic action sampling by neighboring agents or unmodeled future maneuvers. Consequently, setting $c = 0$ leaves zero buffer against prediction errors and fails to prevent collisions; the MCCBF requires tuning both a positive clearance margin $c \in \{3\text{ m}, 5\text{ m}\}$ and a larger decay rate ($\alpha = 0.2$).

\paragraph{Candidate Action Pruning.}
Evaluating all $54$ discrete actions over $H = 10$ ticks for every actor requires $540$ KBM and observation steps per actor per tick ($\sim 8.0\text{ s}$ wall time per simulation tick for 60 worlds per GPU). To make lookahead tractable, the default MCCBF configuration prunes the candidate set to at most $23$ actions per actor: the subject's top-4 highest-probability actions under $\pi(\cdot \mid o_t)$, $18$ fixed escape actions (all $6$ longitudinal jerk levels crossed with extreme-left, zero, and extreme-right lateral jerk, ensuring both emergency and mild braking maneuvers are always available), and---under stochastic evaluation---the subject's sampled action $u_{\text{sample}} \sim \pi(\cdot \mid o_t)$ so that a feasible sample is never rejected merely for falling outside the top-4 + escape subset. Unscored actions are assigned $-\infty$ and treated as infeasible.

\subsection{Nominal Trajectory Forecasts and Pessimistic Braking Futures}

We evaluated six nominal models for predicting the trajectories $\hat{x}^{\text{nom}}_{t+1:t+H}$ of neighboring actors:
\begin{itemize}
    \item \textbf{Policy rollout (MAP):} At each lookahead tick $k$, every controlled actor reconstructs its simulated observation and steps its KBM under the policy's most likely action $\argmax_a \pi(a \mid \hat{o}_{t+k-1})$. Note that this forecast is privileged in self-play because it assumes exact access to the weights of the policy governing surrounding traffic; neighboring actors do not react to the deciding subject's hypothetical trajectory deviations.
    \item \textbf{Constant curvature:} Each actor maintains its current speed $v_t$ and path curvature $\kappa_t$, advancing along a circular arc with turn increment $\Delta\psi = v_t \kappa_t \Delta$ per tick (reducing to straight-line motion when $\kappa_t = 0$).
    \item \textbf{Constant velocity:} Each actor moves in a straight line along its current heading $\psi_t$ at constant speed $v_t$.
    \item \textbf{Constant-velocity lane-keep (CV lane-keep):} Each actor maintains its current speed $v_t$ and its lateral offset $x_f$ from its localized lane centerline, turning with the lane heading evaluated half a step ahead (which preserves lateral offset on circular lanes to third order in $\Delta$). Actors localized off-road fall back to straight-line constant-velocity motion.
    \item \textbf{Constant-acceleration lane-keep (CA lane-keep):} Follows the localized lane identically to CV lane-keep, but also holds each actor's current longitudinal acceleration $a_t$, with speed clamped to $[0, v_{\max}]$ so decelerating actors stop rather than reversing and accelerating actors saturate at the speed limit.
    \item \textbf{IDM lane-keep:} Follows the localized lane like CA lane-keep, but at each lookahead tick re-identifies the nearest lead vehicle ahead along its arc (within $60\text{ m}$) and applies longitudinal acceleration $\min\{a_t,\, a_{\text{IDM}}\}$ bounded below by the vehicle deceleration limit, where $a_{\text{IDM}} = a_{\max}\big(1 - (s^\star / s)^2\big)$ is the Intelligent Driver Model acceleration with bumper gap $s$, desired gap $s^\star = s_0 + v T_{\text{hw}} + v \Delta v / (2\sqrt{a_{\max} b_{\text{comf}}})$, $a_{\max} = 2.0\text{ m/s}^2$, $b_{\text{comf}} = 3.0\text{ m/s}^2$, $T_{\text{hw}} = 1.0\text{ s}$, and $s_0 = 2.0\text{ m}$.
\end{itemize}

Because erratic drivers initiate unexpected hard braking ($j = -15\text{ m/s}^3$) at random ticks, a single deterministic forecast cannot anticipate sudden deceleration before it begins. To introduce pessimism without branching over multi-agent action trees, we pair each nominal forecast with one of four braking assumptions over a window of $T_{\text{brake}}$ ticks ($1.5\text{ s}$ / $5$ ticks for policy rollout; $3.0\text{ s}$ / $10$ ticks for the kinematic predictors), constructed by re-parameterizing each neighbor's longitudinal distance along its predicted nominal path polyline (clamped to never exceed the nominal distance or reverse):
\begin{itemize}
    \item \textbf{No braking future:} Only the nominal trajectory $\hat{x}^{\text{nom}}_{t+1:t+H}$ is evaluated ($T_{\text{brake}} = 0$).
    \item \textbf{Hold $\min(0, a)$:} In the second future $\hat{x}^{\text{brake}}$, each neighbor holds constant longitudinal acceleration $a' = \min(0, a_t)$ for $T_{\text{brake}}$ ticks (and $0$ thereafter). Neighbors currently accelerating or cruising ($a_t \ge 0$) coast at constant speed $v_t$, whereas neighbors already braking ($a_t < 0$) continue decelerating at their current rate without ramping down to emergency limits.
    \item \textbf{Brake to $-0.5\text{ m/s}^2$:} Each neighbor ramps its acceleration down at jerk $j_{\text{brake}} = -3.0\text{ m/s}^3$ to a floor of $\min(a_t, -0.5\text{ m/s}^2)$ for $T_{\text{brake}}$ ticks, then holds speed.
    \item \textbf{Brake to $-1.0\text{ m/s}^2$:} Each neighbor ramps its acceleration down at $j_{\text{brake}} = -3.0\text{ m/s}^3$ to a floor of $\min(a_t, -1.0\text{ m/s}^2)$ for $T_{\text{brake}}$ ticks, then holds speed.
\end{itemize}

\begin{figure}[t]
\centering
\includegraphics[width=\textwidth]{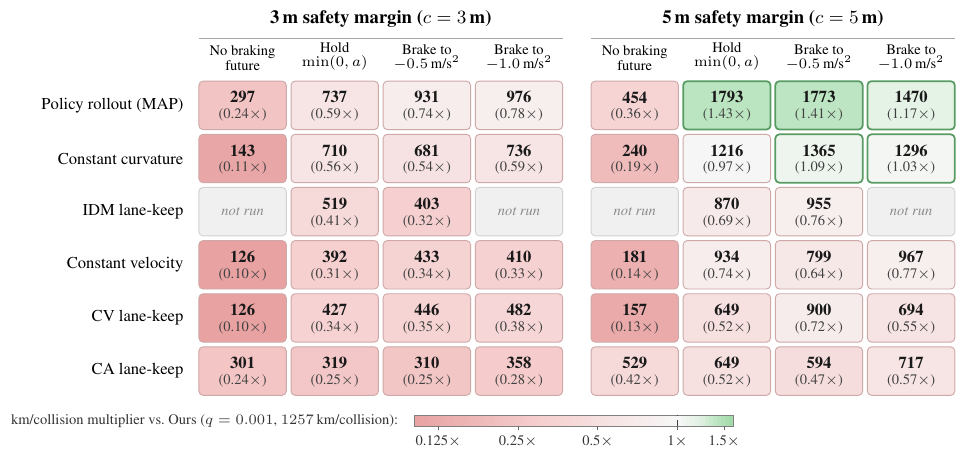}
\caption{Comparison of Monte Carlo CBF variants across trajectory predictors (rows), pessimistic braking futures (columns), and safety margins ($c = 3\text{ m}$ left, $c = 5\text{ m}$ right) on the 480-world synthetic evaluation suite (seed 1, sampled actions, $\alpha = 0.2$, top-4 + 18 escape + sampled action candidates). Each cell reports the collision rate in km/collision (bold) and the multiplier relative to our $q = 0.001$ learned CBF's pooled 20-barrier rate ($1257.4$~km/collision across the 20 barriers of Table~\ref{tab:sp_results}). Green cells exceed our method's pooled km/collision ($>1.0\times$); red cells underperform it ($<1.0\times$). The ``MC, nominal'' and ``MC, pessimistic'' rows in Table~\ref{tab:sp_results} correspond to Policy rollout (MAP) at $c = 5\text{ m}$ with ``No braking future'' ($454$~km/collision, $0.36\times$) and ``Hold $\min(0, a)$'' ($1793$~km/collision, $1.43\times$), respectively.}
\label{fig:supp_mc_grid}
\end{figure}

\subsection{Results and Ablations}

Figure~\ref{fig:supp_mc_grid} presents the full $6 \times 4$ grid of predictors and braking futures at both $c = 3\text{ m}$ and $c = 5\text{ m}$ safety margins on the 480-world evaluation suite (seed 1). Several trends stand out:
\begin{itemize}
    \item \textbf{Nominal rollouts alone are insufficient:} Without a pessimistic braking future (first column of each panel), every predictor underperforms our learned $q = 0.001$ barrier by a wide margin, achieving only $0.10\times$ to $0.42\times$ our method's km/collision ($126$ to $529$~km/collision). Even privileged MAP policy rollouts reach only $297$~km/collision ($0.24\times$) at $c = 3\text{ m}$ and $454$~km/collision ($0.36\times$, reported as ``MC, nominal'' in Table~\ref{tab:sp_results}) at $c = 5\text{ m}$. Among nominal-only predictors, CA lane-keep performs best ($529$~km/collision at $5\text{ m}$) because its nominal forecast already extrapolates ongoing deceleration when a neighbor begins braking.
    \item \textbf{Impact of pessimistic braking futures and predictor fidelity:} Adding a parallel braking future improves collision avoidance by $3\times$ to $5\times$ across almost all predictors. However, out of the 44 evaluated cells in Figure~\ref{fig:supp_mc_grid}, only 5 cells exceed the $1257.4$~km/collision pooled 20-barrier rate of our learned CBF---all at the larger $c = 5\text{ m}$ margin when combining a braking future with either privileged MAP policy rollouts (up to $1793$~km/collision, $1.43\times$, reported as ``MC, pessimistic'' in Table~\ref{tab:sp_results}) or constant-curvature extrapolation (up to $1365$~km/collision, $1.09\times$). Holding $\min(0, a)$ and ramping deceleration to $-0.5\text{ m/s}^2$ perform similarly, whereas stronger deceleration assumptions ($-1.0\text{ m/s}^2$ or $-3.0\text{ m/s}^2$, which reached $1585$~km/collision for policy rollout at $5\text{ m}$) offer no further gain.
    \item \textbf{Sensitivity to safety margin $c$, decay rate $\alpha$, and candidate pruning:} Every predictor--braking combination performs substantially better at $c = 5\text{ m}$ than at $c = 3\text{ m}$ (by $1.25\times$ to $2.4\times$ in km/collision); at $c = 3\text{ m}$, no MCCBF variant comes within $0.78\times$ of our learned method. Using our learned CBF's decay rate $\alpha = 0.05$ in place of $\alpha = 0.2$ severely degrades MCCBF performance, dropping policy rollout + hold $\min(0, a)$ at $5\text{ m}$ from $1793$ to $541$~km/collision ($0.43\times$) and constant curvature + $-0.5\text{ m/s}^2$ from $1365$ to $368$~km/collision ($0.29\times$). Counterintuitively, scoring all $54$ discrete actions instead of the pruned top-4 + 18 escape candidate set also reduces km/collision---from $1793$ to $1173$~km/collision ($0.93\times$) for policy rollout and from $1365$ to $1111$~km/collision ($0.88\times$) for constant curvature---while more than doubling filter latency from $3.5\text{ s}$ to $8.0\text{ s}$ per tick, because unconstrained search over all 54 actions occasionally selects aggressive low-probability swerves that appear safe under deterministic lookahead but collide under stochastic traffic.
    \item \textbf{Multi-seed evaluation and computational cost:} Replicating the top MCCBF variants across three evaluation seeds (seeds 1, 101, and 202) shows that seed 1 is slightly favorable to the MCCBF: pooled across all three seeds, policy rollout + hold $\min(0, a)$ ($1.5\text{ s}$, $5\text{ m}$) achieves $1462$~km/collision ($1.16\times$ the Table~\ref{tab:sp_results} 20-barrier pooled rate, and $0.65\times$ the $2262$~km/collision achieved on the same three seeds by a reference $q = 0.001$ barrier), while constant curvature + $-0.5\text{ m/s}^2$ achieves $1244$~km/collision ($0.99\times$ the 20-barrier pooled rate). Even with candidate pruning, the MCCBF requires $2732$--$3533\text{ ms}$ per simulation tick ($4.8\times$ to $6.3\times$ slower than the $565\text{ ms}$ learned filter).
\end{itemize}

\section{Experimental Details}
\label{sec:supp_experimental_details}

This section summarizes the experimental setup, hyperparameter tuning procedures, evaluation protocols, and uncertainty estimation methods used to generate all tables in the main paper and supplement.

\subsection{Synthetic Environment Experiments}
\label{sec:supp_synthetic_details}

\begin{figure}[h]
\centering
\includegraphics[width=\textwidth]{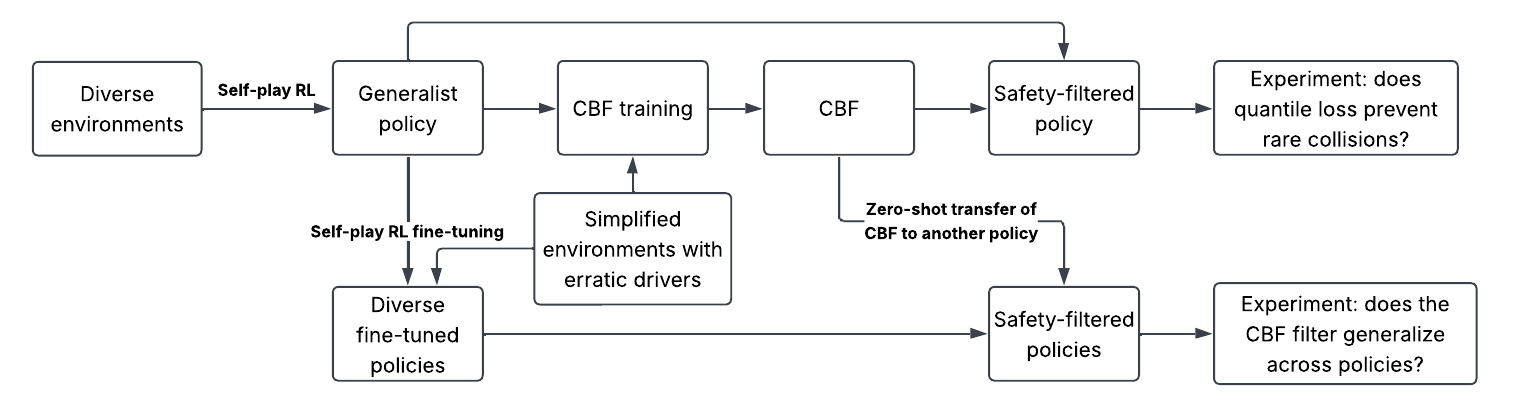}
\caption{Overview of synthetic experiments}
\label{fig:synth_experiments_overview}
\end{figure}

\paragraph{Environment and Base Policy.}
The synthetic experiments use circular multi-lane track environments, with 5 circular worlds packed per map, no cloverleafs or stationary obstacles, a simulation timestep of $\Delta = 0.3\text{ s}$, and a maximum episode length of 600 ticks ($180\text{ s}$). A world resets early when more than $8\%$ of its controlled actors enter a terminal state. To induce rare, safety-critical events, up to $10\%$ of actors in each world are randomly assigned erratic-driver behavior, which periodically triggers unexpected hard braking. Actors receive noisy observations including lane-line dropout ($10\%$), road-edge dropout ($35\%$), map rotation noise ($\sigma = 0.1^\circ$), false-positive NPC detections ($2\%$), neighbor acceleration dropout ($10\%$), and simulated perception delay.

The nominal base policy is a discrete-action self-play RL policy with $54$ longitudinal- and lateral-jerk actions integrated via a rear-axle kinematic bicycle model (KBM). The base policy was trained on tiled real-world maps without erratic drivers; consequently, when evaluated zero-shot in the packed-circle environment with erratic drivers enabled, it experiences a collision roughly every $35$--$57\text{ km}$.

\paragraph{Predictor Architecture.}
For the synthetic experiments, the CBF predictor uses the observation-encoder architecture of the pretrained policy critic and a freshly initialized three-layer MLP with width 4096.
Alongside the barrier output at the selected deployment quantile, the predictor estimates 32 continuation quantiles at midpoint levels $\tau_j = (j + 1/2)/32$, $j = 0, \dots, 31$.
These auxiliary outputs approximate the continuation distribution used to construct training targets.
Targets are computed with an exponential-moving-average network, and gradients are not propagated through target construction.
The target discount is fixed at $\lambda = 0.1\text{ s}^{-1}$.

\paragraph{CBF Architecture and Training Protocol.}
All synthetic CBF training runs execute on 8 H100 GPUs using Distributed Data Parallel (DDP). In each training phase, each of the 8 ranks collects a 64-tick rollout across 60 parallel worlds (12 circle maps of 5 worlds per rank, totaling 480 worlds across ranks). The first 2 phases serve as an unfiltered warmup; from phase 2 onward, the learned filter is applied to $100\%$ of controlled actors during data collection. A rolling replay buffer retains the 4 most recent phases. After each rollout phase, discounted safety targets are recomputed over the replay buffer using an exponential moving average (EMA) target network ($\tau = 0.005$) with a fixed continuous-time discount rate $\lambda = 0.1\text{ s}^{-1}$ and a clearance cap of $10\text{ m}$ computed over the 20 nearest actors. When evaluating candidate next states for the one-step CBF condition $B(F(x_t, u)) \geq (1 - \alpha) B(x_t)$, the deciding actor is propagated through the exact KBM for all 54 candidate actions while neighboring actors are propagated under a constant-velocity model. Each phase performs 2 training epochs over the replay buffer with a per-rank minibatch size of $16{,}384$, AdamW optimizer, gradient norm clipping at $1.0$, and \texttt{bfloat16} mixed-precision inference, for a total of 38 phases.

\paragraph{Hyperparameter Tuning.}
Hyperparameters for the synthetic CBF learner were selected via a sequence of controlled ablations on the 40-world evaluation suite:
\begin{itemize}
    \item \textbf{Backbone capacity and initialization:} The CBF network copies the observation encoder from the pretrained policy critic. A sweep over MLP backbone widths $\{1024, 2048, 4096\}$, depths $\{3, 5, 7\}$, and residual connections showed that freshly orthogonally initialized 3-layer MLPs of width 2048 or 4096 substantially outperform the warm-started $1024 \times 3$ critic backbone, while 5- and 7-layer plain MLPs suffer late-training regressions unless paired with residual connections and a reduced learning rate. A freshly initialized $4096 \times 3$ MLP with output bias initialized to the $10\text{ m}$ clearance cap was selected as the default architecture.
    \item \textbf{Learning rate and target discount schedule:} Lowering the per-rank learning rate from $3 \times 10^{-4}$ to $1 \times 10^{-4}$ (effective learning rate $8 \times 10^{-4}$ across 8 GPUs) eliminated late-training drift across all tested architectures. Holding the target discount rate fixed at $\lambda = 0.1\text{ s}^{-1}$ (without annealing) outperformed annealing $\lambda \to 0$, which caused filter interventions to decay prematurely.
    \item \textbf{Distributional quantile bootstrap and target quantile $q$:} Naive quantile regression ($K = 0$) at $q = 0.01$ suffered runaway pessimism because bootstrapping from a low quantile compounds across rollout boundaries. Introducing a $K = 32$ equal-mass quantile grid ($q_j = (j + 0.5)/32$ for $j \in \{0, \dots, 31\}$) alongside the barrier output stabilized training across all quantiles ($K = 8$ performed comparably). Sweeping $q \in \{0.5, 0.1, 0.01, 0.001, 0.0001\}$ showed monotonic collision reductions down to $q = 0.001$, whereas $q = 0.0001$ induced excessive braking without further reducing collisions.
    \item \textbf{CBF decay parameter $\alpha$:} As shown in Table~\ref{tab:supp_alpha_sweeps}, sweeping $\alpha \in \{0.2, 0.1, 0.05, 0.025, 0.01\}$ identified $\alpha = 0.05$ as the Pareto knee for $q = 0.001$.
\end{itemize}

\paragraph{Summary of Table~\ref{tab:sp_results} and Table~\ref{tab:supp_alpha_sweeps} Configurations.}
Every row in Table~\ref{tab:sp_results} and Table~\ref{tab:supp_alpha_sweeps} uses the $4096 \times 3$ architecture, $\text{lr} = 10^{-4}$, $\lambda = 0.1\text{ s}^{-1}$, and $\alpha = 0.05$ (unless otherwise specified in Table~\ref{tab:supp_alpha_sweeps}), and evaluates the barrier after 38 training phases with stochastic policy actions (where filtered actors keep their sampled action if feasible and otherwise resample from the policy restricted to feasible actions). Table~\ref{tab:sp_results} uses the 480-world evaluation and Table~\ref{tab:supp_alpha_sweeps} the 40-world evaluation described under Evaluation Protocol below:
\begin{itemize}
    \item \textbf{Unfiltered:} The nominal policy executed without filtering, in the same $n = 20$ evaluation runs as Ours ($q = 0.001$, $\alpha = 0.05$).
    \item \textbf{Naive $q = 0.01$:} Pinball loss at $q = 0.01$ without distributional bootstrapping ($K = 0$), where the barrier bootstraps directly from its own target-network output ($n = 3$ training seeds, evaluated on the 40-world suite with deterministic argmax actions).
    \item \textbf{L2 ($\alpha \in \{0.2, 0.1, 0.05, 0.025, 0.01\}$):} Mean-squared-error loss ($K = 0$) trained on stochastic rollouts ($n = 3$ seeds per $\alpha$ in Table~\ref{tab:supp_alpha_sweeps}). The L2 row of Table~\ref{tab:sp_results} uses the four $\alpha = 0.05$ barriers of Table~\ref{tab:supp_l2_generalization}.
    \item \textbf{MAP+L2:} L2 loss ($K = 0$, $\alpha = 0.05$) trained on deterministic rollouts (where all actors take their argmax action during training) and evaluated under stochastic rollouts ($n = 4$ seeds).
    \item \textbf{Ours ($q \in \{0.5, 0.1, 0.01, 0.001\}$):} Distributional quantile regression ($K = 32$) trained and evaluated with stochastic rollouts, with $n = 8$ training seeds for $q \in \{0.5, 0.1, 0.01\}$, $n = 20$ training seeds for $q = 0.001$ at $\alpha = 0.05$, and $n = 3$ training seeds for $q = 0.001$ at $\alpha \in \{0.2, 0.1, 0.025, 0.01\}$. Barrier seeds 0--3 of $q = 0.001$ at $\alpha = 0.05$ are the four barriers used in Table~\ref{tab:supp_l2_generalization}.
\end{itemize}

\paragraph{Policy Generalization Experiments (Table~\ref{tab:supp_l2_generalization}).}
To test zero-shot transfer across driving styles, we froze the first 4 trained $q = 0.001$ barriers (seeds 0--3) and evaluated them on policies fine-tuned from the base checkpoint. Fine-tuning was performed using PPO on packed-circle worlds (195 circle worlds per rank on 8 H100 GPUs) with observation noise and erratic drivers enabled, for 100 PPO episodes at $0.03\times$ the base learning rate ($\text{lr} = 6.75 \times 10^{-5}$):
\begin{itemize}
    \item \textbf{Control ($3$ policy seeds):} Default reward scales.
    \item \textbf{No comfort cost ($2$ policy seeds):} Comfort penalty removed ($\alpha_{\text{comfort}} = 0$).
    \item \textbf{Aggressive ($2$ policy seeds):} $\alpha_{\text{collision}} = 0.1$, $\alpha_{\text{comfort}} = 0$, and velocity reward doubled ($\alpha_{\text{velocity}} = 30$).
    \item \textbf{Cautious ($2$ policy seeds):} Collision and comfort penalties tripled ($\alpha_{\text{collision}} = 3$, $\alpha_{\text{comfort}} = 3$).
    \item \textbf{No collision cost ($2$ policy seeds):} Collision and close-following penalties removed ($\alpha_{\text{collision}} = 0$, $c_{\text{close\_following}} = 0$).
    \item \textbf{Myopic ($2$ policy seeds):} Same as no collision cost, plus PPO discount factor reduced from $\gamma = 0.995$ ($\sim 60\text{ s}$ horizon) to $\gamma = 0.95$ ($\sim 6\text{ s}$ horizon). Because collisions terminate an episode, shortening the discount horizon removes the implicit penalty of lost future reward that otherwise keeps collision-cost-free policies cautious.
\end{itemize}
Each fine-tuned policy checkpoint was evaluated against each of the 4 frozen barriers ($3 \times 4 = 12$ evaluations for the control; $2 \times 4 = 8$ evaluations for each other variant; $1 \times 4 = 4$ evaluations for the un-fine-tuned baseline policy).

\paragraph{Evaluation Protocol, Error Bars, and Relation Between Table~\ref{tab:sp_results} and Table~\ref{tab:supp_l2_generalization}.}
In all synthetic evaluations, each rank simulates its assigned worlds for 200 ticks ($60\text{ s}$) without world resets, replaying identical initial states and erratic-driver random streams across unfiltered and filtered modes. For each evaluation run, event counts and travel distance are summed (pooled) across all controlled actors and all 8 GPU ranks to compute a single run-level rate (e.g., $\text{km}/\text{collision} = \text{total travel km} / \max(\text{collisions}, 1)$). Table entries report the sample mean $\pm$ standard error of the mean ($\text{s.e.} = s / \sqrt{n}$) across the $n$ evaluation runs in each row.

We use two evaluation suites. The \emph{480-world} suite (Table~\ref{tab:sp_results} except the Naive row, and Table~\ref{tab:supp_l2_generalization}) re-evaluates each frozen barrier on 60 worlds per rank ($480$ worlds, $\sim 155.7\text{k km}$ per run). The \emph{40-world} suite (Table~\ref{tab:supp_alpha_sweeps} and the Naive row of Table~\ref{tab:sp_results}) is the in-training evaluation at phase 38, with 5 worlds per rank ($40$ worlds, $\sim 12.9\text{k km}$ per run). In both suites the worlds are generated from a fixed per-rank seed, so every run replays the same worlds; the per-run rollout seed, set to the barrier's training seed, only changes the sampled actions. Values from the two suites are not comparable. The 40-world sample has a denser mix of erratic-driver interactions (unfiltered: $34.5$ vs.\ $56.8\text{ km}/\text{collision}$), and its small collision counts bias the mean of per-run ratios upward: by Jensen's inequality, $\mathbb{E}[X/Y] > \mathbb{E}[X]/\mathbb{E}[Y]$ when the per-run collision count $Y$ is small and noisy. For $q = 0.001$ at $\alpha = 0.05$, filtered runs on the 40-world suite average $13.1$ collisions, and the mean of ratios ($1426.6\text{ km}/\text{collision}$) exceeds the ratio of pooled totals ($\approx 983$) by about $45\%$. On the 480-world suite the same 20 barriers average $123.8$ collisions per run, and the mean of ratios ($1372.7$) exceeds the pooled ratio ($1257.4$) by about $9\%$.

The ``Ours ($q = 0.001$)'' row of Table~\ref{tab:sp_results} ($1372.7 \pm 93.2\text{ km}/\text{collision}$, $n = 20$) and the ``Baseline'' $q = 0.001$ row of Table~\ref{tab:supp_l2_generalization} ($1530 \pm 130$, $n = 4$) use the same policy, barrier recipe, and 480 worlds. They differ only in which barriers they average over. The $q = 0.001$ rows of Table~\ref{tab:supp_l2_generalization} use barrier seeds 0--3, the four barriers frozen for the transfer study, which are a subset of the 20 seeds in Table~\ref{tab:sp_results}. These four happen to score above the other 16 ($1333 \pm 111$ for seeds 4--19). The gap is about $1.2$ combined standard errors, so it is consistent with seed-to-seed variation: individual barriers range from $810$ to $2103\text{ km}/\text{collision}$ ($192$ to $74$ collisions per run). Evaluation noise is small by comparison: re-running the seed-0 evaluation reproduced $124$ collisions against the original $126$. Because every $q = 0.001$ row of Table~\ref{tab:supp_l2_generalization} uses the same four barriers, those rows remain a paired comparison across policies. Their absolute rates, however, likely overstate what an average barrier achieves by a similar margin. The relative collision reduction from filtering agrees between Table~\ref{tab:sp_results} and the baseline row of Table~\ref{tab:supp_l2_generalization}: $95.5\%$ in Table~\ref{tab:sp_results} ($123.8$ vs.\ $2774.9$ collisions per run) and $96.3\%$ for seeds 0--3 ($104.0$ vs.\ $2780.2$).

\subsection{Real Environment (WOSAC) Experiments}
\label{sec:supp_wosac_details}

\paragraph{Dataset, Base Policy, and Filtering Setup.}
The real-world experiments in Table~\ref{tab:wosac} are conducted on the Waymo Open Sim Agents Challenge (WOSAC) benchmark~\cite{montali2023waymoopensimagents}, which requires generating 8-second closed-loop multi-agent rollouts at $10\text{ Hz}$ ($80$ steps) conditioned on 1 second of logged history. We use a pretrained SMART model~\cite{wu2024smartscalablemultiagentrealtime} as the nominal imitation-learned policy $\pi$, which autoregressively predicts categorical distributions over discrete next-step motion tokens for all agents.

To avoid fitting the barrier to spurious bounding-box overlaps present in logged pedestrian and cyclist tracks, the learned neural CBF filter is applied exclusively to vehicle actors, while pedestrians and cyclists follow unfiltered SMART predictions. Similarly, the SPACeR baseline results~\cite{chang2026spacer} are taken directly from~\cite{chang2026spacer}, where SPACeR controls vehicles (fine-tuned from a CAT-K~\cite{zhang2025closed} anchor model) and replays logged trajectories for non-vehicle agents. Relative percentage changes in Table~\ref{tab:wosac} are computed for each method against its respective base model (unfiltered SMART for our method; CAT-K as reported in~\cite{chang2026spacer} for SPACeR) so that each comparison is scored within the same evaluation pipeline.

\paragraph{Evaluation Protocol and Uncertainty Estimation.}
We evaluate unfiltered SMART and our filtered SMART policy on a 10,000-scenario subset of the WOSAC validation split, rolling out 32 parallel stochastic simulation worlds per scenario following the standard WOSAC evaluation protocol. WOSAC realism meta-metrics and component buckets (kinematic, interactive, and map-based likelihood scores), minimum average displacement error (minADE), collision rates (all pairs, vehicle, pedestrian, and cyclist), and filter intervention rates (percentage of vehicle agent-ticks on which the nominal sampled action violated the CBF condition) are aggregated across the evaluated scenarios. Numbers in parentheses in Table~\ref{tab:wosac} denote the standard error of the mean in the last reported digit(s).

\paragraph{Collision Rates.} An agent-rollout counts as colliding if, at any of its 80 future poses (sampled at $10\text{ Hz}$), its box (a rectangle with the logged length and width, oriented by heading) overlaps or touches the box of another agent that is valid at the current step. Each agent is checked against its 16 nearest other agents within $50\text{ m}$ by centroid distance. Agents that already overlap or touch another agent at the current step ($t=0$; about $3\%$ of agents in the logged data) are excluded from all collision rates, so every policy is scored on the same agents. A collision rate is the number of colliding agent-rollouts divided by the number of included agent-rollouts, pooled over all scenarios and all $32$ rollouts per scenario. Per-type rates restrict both counts to one agent type, but the partner may be of any type; the all-pairs rate counts every pair, including pedestrian--pedestrian contacts. Logged rates use the same definition on the logged future, where invalid steps never collide. Under the SPACeR protocol (bottom group of Table~\ref{tab:wosac}), where pedestrians and cyclists replay their logs, their collisions are counted the same way. These are our own geometric counts, not WOSAC's collision-indication likelihood or its \texttt{simulated\_collision\_rate}, which scores only the evaluated tracks.

\subsection{WOSAC Barrier Training and Filter Details}
\label{sec:supp_wosac_training}

This section specifies the ``Ours'' filter of Tables~\ref{tab:wosac} and~\ref{tab:wosac_ablation} (row R4). The SMART policy is frozen throughout; only the barrier $B_\theta$ is trained.

\paragraph{Time Discretization and Safety Margin.}
One CBF tick is one SMART decision step ($\Delta = 0.5\text{ s}$, 2~Hz); each 8~s rollout has $T = 16$ ticks. The constraint $h(x)$ is the minimum signed polygon distance between the agent's box and the boxes of its 16 nearest agents (by centroid, within $50\text{ m}$), capped at $10\text{ m}$. Boxes use the logged length and width. Because the filter targets car-car collisions, $h$ counts only vehicle-vehicle pairs, and only vehicles are filtered; pedestrians and cyclists remain in the barrier's observation and follow unfiltered SMART samples. Agents that overlap another agent at the current state ($\approx 3\%$, mostly logged box artifacts) are never filtered and are excluded from the training targets.

\paragraph{Barrier Architecture.}
$B_\theta$ takes an ego-centric observation in the deciding vehicle's frame:
\begin{itemize}
    \item \textbf{Ego features (14):} speed, velocity, yaw rate, acceleration, box size, agent type, $h(x)$, maximum neighbor inverse time-to-collision, and vehicle-only clearance.
    \item \textbf{Neighbor features (22 per neighbor, 16 nearest):} relative pose, velocity, relative velocity, acceleration, yaw rate, box size, type, box signed distance, closing speed, inverse time-to-collision, and the gap extrapolated $0.5\text{ s}$ ahead.
    \item \textbf{Map features (31 per segment, 16 nearest within $35\text{ m}$):} road-graph polyline segments with point and polygon types and traffic-light state.
\end{itemize}
Ego, neighbor, and map features are each embedded by an MLP (width 256) and fused by two pre-norm multi-head cross-attention blocks (4 heads). The neighbor and map tokens are masked-max-pooled, followed by LayerNorm and a $3 \times 2048$ MLP. The ``L2'' rows of Table~\ref{tab:wosac} use the same architecture and inputs with a scalar MSE head. Rows R1--R3 of Table~\ref{tab:wosac_ablation} drop the map features.

\paragraph{Categorical Barrier Distribution and Targets.}
The head outputs logits over 120 bins spanning $[-5, 10]\text{ m}$, with a bin edge at exactly $0\text{ m}$. The barrier value $B_\theta(x, q)$ is the inverse of the piecewise-linear CDF at quantile $q$; we train and deploy at $q = 0.01$. Targets follow the backward recursion of Proposition~\ref{prop:recursive_cbf_target} with $\lambda = 0.1\text{ s}^{-1}$ held fixed ($\gamma = e^{-\lambda\Delta} \approx 0.951$). Two modifications make the targets collision-aware:
\begin{itemize}
    \item \textbf{Collision handling:} If any of a tick's five 10~Hz poses overlaps another vehicle, that tick's next-state clearance is the swept minimum, and a $1\text{ m}$ collision penalty is subtracted.
    \item \textbf{Monotonic targets:} Targets are kept monotone across grazing overlaps, so a shallow graze cannot mask a deeper subsequent collision.
\end{itemize}
The bootstrap at the rollout end uses the inverse CDF of an EMA target network ($\tau = 0.005$) at the 32 midpoint levels $(j + 0.5)/32$. Each state therefore receives 32 targets, projected onto the bins as an equal-weight mixture of sign-preserving two-hot distributions and fitted by cross-entropy. Targets are recomputed with the target network before every training epoch, and gradients do not flow through them. The cross-entropy itself does not depend on $q$, which enters only through the inverse-CDF readout used by the filter.

\paragraph{Filter.}
At each tick, each vehicle selects its next token as follows:
\begin{enumerate}
    \item \textbf{Candidates:} SMART's top-64 tokens, with probabilities given by the top-$k$ softmax at temperature 1.0.
    \item \textbf{Next-state prediction:} Each candidate's next state places the token's final box at the agent's current pose. Other agents move according to their own argmax (MAP) token.
    \item \textbf{CBF condition:} A candidate is feasible if $B_\theta(x', q) \ge (1 - \alpha) B_\theta(x, q)$ with $\alpha = 0.4$ and margin $c = 0$. When $B_\theta(x, q) < 0$, the required per-tick increase is capped at $0.25\text{ m}$.
    \item \textbf{Swept 10~Hz check:} $B_\theta(x', q)$ is capped by the candidate's minimum swept clearance over the five 10~Hz substeps against the other agents' predicted motion. The swept clearance must also exceed $0.05\text{ m}$.
    \item \textbf{Selection:} The policy's sampled token is kept when feasible; otherwise a token is resampled from the policy restricted to feasible candidates.
    \item \textbf{Emergency maneuvers:} If no policy candidate is feasible, the candidate set is extended with 325 speed-matched kinematic maneuvers (hard and firm braking, brake-and-swerve, and straight escapes) appended to the token vocabulary.
    \item \textbf{Fallback:} If nothing is feasible, the candidate maximizing the CBF margin plus $0.05$ times its policy log-probability is chosen.
\end{enumerate}
Interventions in Tables~\ref{tab:wosac} and~\ref{tab:wosac_ablation} count vehicle agent-ticks on which the sampled token is replaced.

\paragraph{Training Protocol.}
Training uses 8 H100 GPUs with DDP. In each phase, each rank rolls out 8 batches of 16 training scenarios. The first 4 phases are unfiltered, and the filter is applied to all vehicles thereafter. For the first 40 phases, the quantile used by the rollout filter is annealed log-linearly from 0.1 to 0.01. A replay buffer holds the 4 most recent phases. Each phase runs 2 epochs of AdamW over the buffer (minibatch 4096, learning rate $10^{-4}$, no weight decay, gradient norm clipping at 1.0, mixed precision). The run lasts 430 phases, about one pass over the $\approx 439\text{k}$ training scenarios, and saves a checkpoint every 10 phases. The categorical and pinball heads anneal the quantile; the L2 head has no quantile to anneal.

\paragraph{Checkpoint Selection.}
Checkpoints are selected on 1,024 tuning scenes $\times$ 4 rollouts (validation permutation seed 1, positions $10{,}000$ onward), using paired deterministic rollouts for the unfiltered and filtered policies. The rule, fixed before evaluation, chooses the checkpoint with the lowest car-car collision rate among those with at most $1.0\%$ interventions at $\alpha = 0.4$. This selects phase 50 for Ours and phase 230 for L2. All reported WOSAC numbers use disjoint scenes: positions $0$--$9{,}999$ of the same permutation for Table~\ref{tab:wosac}, and positions $0$--$1{,}999$ for Table~\ref{tab:wosac_ablation}. Every filter comes from a single training seed.

\section{Additional WOSAC Ablation Results: \texorpdfstring{$\alpha$}{alpha} Sweeps}
\label{sec:supp_wosac_alpha_sweep}

\begin{figure}[t]
\centering
\includegraphics[width=0.6\textwidth]{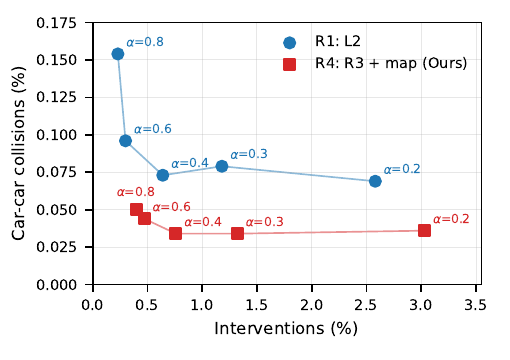}
\caption{Car-car collision rate vs.\ intervention rate for R1 (L2) and R4 (ours) of Table~\ref{tab:wosac_ablation} at $\alpha \in \{0.2, 0.3, 0.4, 0.6, 0.8\}$, all agents controlled by SMART. Evaluated on the 1,024 tuning scenes $\times$ 4 rollouts used for checkpoint selection, which are disjoint from the 2,000 held-out scenes of Table~\ref{tab:wosac_ablation}; values at $\alpha = 0.4$ therefore differ from that table. The unfiltered policy ($2.93\%$ car-car collisions) is off the scale.}
\label{fig:wosac_ablation_alpha}
\end{figure}

Table~\ref{tab:wosac_ablation} ablates the components of our SMART filter by adding them one at a time, starting from an L2-trained CBF, with all other settings fixed. Pinball loss over a quantile grid (R2) alone does not reduce collisions relative to L2 (R1) at a comparable intervention rate. Replacing it with a categorical distribution over $B_\theta$ (R3) reduces car-car collisions by 44\% relative to R2, with fewer interventions and higher realism. Adding map and traffic-light inputs (R4) has no significant effect on either collisions or realism. Figure~\ref{fig:wosac_ablation_alpha} shows that the gap between R1 and R4 holds across the range of $\alpha$.

\begin{table}[t]
\centering
\scriptsize
\setlength{\tabcolsep}{4pt}
\begin{tabular}{l S[table-format=1.4] S[table-format=1.3] S[table-format=1.2] S[table-format=1.3] S[table-format=1.2]}
    \toprule
    & {WOSAC} & & \multicolumn{2}{c}{Collisions (\%)} & \\
    \cmidrule(lr){2-2} \cmidrule(lr){4-5}
    Method & {Realism} & {\makecell{minADE\\(m)}} & {\makecell{All\\pairs}} & {\makecell{car-car \\ \includegraphics[height=1.25em]{emoji_car.png}\includegraphics[height=1.25em]{emoji_car.png}}} & {\makecell{Interv.\\(\%)}} \\
    \midrule
    Unfiltered SMART          & 0.7667 & \bfseries 1.318 & 4.57 & 3.11 & {--} \\
    R1: L2 & 0.7693 & 1.352 & 1.79 & 0.088 & 0.64 \\
    R2: Quantile grid & 0.7693 & 1.332 & 1.77 & 0.081 & 1.28 \\
    R3: Categorical & 0.7702 & 1.330 & \bfseries 1.71 & \bfseries 0.046 & 0.85 \\
    R4: R3 + map (Ours) & \bfseries 0.7705 & 1.326 & 1.72 & 0.052 & 0.77 \\
    \bottomrule
\end{tabular}
\caption{Ablation study}
\label{tab:wosac_ablation}
\end{table}

Figure~\ref{fig:wosac_ablation_alpha} sweeps $\alpha$ for the L2 filter (R1) and our filter (R4) of Table~\ref{tab:wosac_ablation}, using the same selected checkpoints. Each point is one filter at one value of $\alpha$; smaller $\alpha$ intervenes more often. At every intervention rate covered by both sweeps, R4 has fewer car-car collisions than R1. R4 stays between $0.034\%$ and $0.050\%$ for all $\alpha$, whereas R1 never falls below about $0.07\%$ and reaches $0.15\%$ at $\alpha = 0.8$. Lowering $\alpha$ below $0.4$ raises interventions without meaningfully reducing collisions for either filter.

\end{document}